\documentclass[
 aip,
 cha,
 amsmath,
 amssymb,
 reprint,
]{revtex4-1}

\usepackage{graphicx}   % Include figure files
\usepackage{dcolumn}    % Align table columns on decimal point
\usepackage{bm}         % Bold math symbols
\usepackage{graphicx}

\usepackage[utf8]{inputenc}
\usepackage[T1]{fontenc}

\usepackage{mathptmx}
\usepackage{amsthm}
\usepackage{amsfonts}
\usepackage{xcolor}
\usepackage{overpic}
\usepackage{subcaption}
\usepackage{tikz}
\usetikzlibrary{fit}

\newtheorem{theorem}{Theorem}
\newtheorem{definition}{Definition}
\newtheorem{example}{Example}
\newtheorem{corollary}{Corollary}

\begin{document}

\title{Balancing Stability and Expressivity in Reservoir Computing}
% Force line breaks with \\

\author{Trevor Larsen}
\email{tlarsen@mathematics.byu.edu}

\author{Dallin Seyfried}
\email{dallin.seyfried@mathematics.byu.edu}

\author{Benjamin Z. Webb}
\email{bwebb@mathematics.byu.edu}

\affiliation{
Department of Mathematics,
Brigham Young University,
Provo, Utah 84602, USA
}

\date{\today}% It is always \today, today,

\begin{abstract}
Reservoir computing has emerged as an effective framework for forecasting dynamical processes, yet our understanding of the relationship between reservoir structure, dynamics, and predictive accuracy remains incomplete. Existing theory primarily emphasizes stability through concepts such as consistency and generalized synchronization, yet consistency alone does not fully explain forecasting performance. To complement stability-based analyses, we introduce four measures of reservoir expressivity—spatial, rate, spectral, and rank diversity—that help quantify the diversity of reservoir responses to a common input. We then establish two related theoretical guarantees for consistency and response diversity: a contraction condition and a diversity-collapse criterion. The contraction condition depends on the reservoir’s effective gain—how strongly its internal network can amplify perturbations—whereas the diversity-collapse criterion depends on its effective connectivity, or the strength at the network’s weakest coupling. Here we present experiments \textcolor{black}{on the Lorenz, Rössler, and Thomas systems} which indicate that accurate forecasting emerges from a balance between stability and expressivity. These experiments reveal two high-accuracy regimes common to each system: the classical regime and a high-performance thinned regime consisting of sparse reservoirs with larger spectral scaling. While both regimes exhibit high consistency, different diversity measures identify one regime or the other, providing complementary information that consistency alone does not capture. These results provide new insight into the role of network structure in reservoir computing and suggest practical principles for reservoir design.
\end{abstract}

\maketitle

\begin{quotation}
Understanding how network structure shapes the dynamics of recurrent systems is central to nonlinear and complex systems theory. In reservoir computing, predictive performance depends not only on whether reservoir responses synchronize under shared inputs, but also on how expressive the reservoir responses are to those inputs. This work frames these two aspects through complementary notions of stability and response diversity, and shows how both \textcolor{black}{are affected by related quantities} combining the spectral scaling and connectivity of the reservoir network. Rather than identifying a single optimal operating regime, the analysis reveals that strong performance can arise in multiple structurally distinct regions of parameter space, each achieving effective predictions through different mechanisms. These results suggest that reservoir performance arises from a balance between stability and expressivity, offering a new perspective on how recurrent systems process time-dependent signals. 
\end{quotation}

\section{\label{intro} Introduction}
Reservoir computing is a machine-learning framework in which a fixed network processes an input signal and a trained output layer combines the resulting responses to predict the future state of the signal. Owing to its efficiency and ability to approximate nonlinear dynamics, reservoirs have become a method widely used for forecasting chaotic and other time-dependent processes \cite{Jaeger2001,Maass2002,Tanaka2019}. Recent work has demonstrated strong performance on chaotic and high-dimensional spatiotemporal systems \cite{Pathak2018Phys, lu2018attractor}, with newer reservoir models being able to reduce training cost and data requirements relative to several alternative machine-learning approaches \cite{Gauthier2021,Barbosa2022}.

A central feature of reservoir computing is that only the output layer is trained, while the underlying network dynamics remain fixed. As a result, predictive performance is determined by the interaction between the input signal, network topology, and the nonlinear dynamics of the reservoir. Despite extensive empirical success, it remains unclear how properties of the reservoir dynamics and the underlying network jointly determine forecasting accuracy.

This question has motivated extensive investigation into the way reservoir architecture influences computational performance. Previous studies have examined a range of network topologies, including random, small-world, scale-free, modular, and clustered architectures \cite{Manevitz2010,Kawai2019,Rodriguez2019,Damicelli2021,Canaday2020}. More recent work has emphasized sparse, structured, and task-dependent connectivity. Performance-guided network evolution and pruning have shown that substantially reduced reservoirs can preserve or even improve computational performance by developing structures adapted to specific tasks \cite{Yadav2025Evolution,Yadav2025Pruning}. Similarly, modular reservoir architectures have exhibited improved memory and robustness relative to homogeneous networks \cite{Houben2026}. \textcolor{black}{Other work has investigated the relationship between reservoir network structure, response covariance rank, and computational performance \cite{CarrollPecora2019}.} Together, these results suggest that predictive capability is determined not only by network size or global spectral properties, but also by the way network topology shapes the reservoir's internal dynamics.

Forecasting chaotic systems provides a natural setting in which to test these ideas. Because chaotic dynamics exhibit sensitive dependence on initial conditions, small errors grow rapidly, causing predictive accuracy to quickly deteriorate. For reservoirs to be effective in this regard they need to balance two competing requirements: \emph{stability}, insensitivity to initial conditions under a common input, and \emph{expressivity}, the ability to retain information associated with the input signal. Too much stability leads to homogeneous dynamics that lack predictive power, while too much expressivity may produce highly variable predictions. Accurate forecasting emerges from a balance of these two often competing aspects of reservoir dynamics.

\textcolor{black}{Several concepts have been used to characterize reservoir stability, including the echo state property, fading memory, consistency, and generalized synchronization \cite{Jaeger2001,Tanaka2019,lu2018attractor,Platt2021}. Yet, stability alone does not seem to fully explain computational performance. Lymburn et al. \cite{Lymburn2019Consistency} demonstrated that inconsistent reservoirs can retain highly consistent response directions and substantial memory capacity. In this direction J\"ungling et al.~\cite{Jungling2022Hierarchy} introduced multivariate measures of consistency spectra and capacities to characterize how input information is distributed across reservoir responses. More recently, Suetani and Parlitz \cite{Suetani2026WeakGS} showed that chaotic forecasting performance depends on specific features of generalized synchronization, rather than simply on whether synchronization occurs. Together, these results indicate that consistency, while important, does not fully characterize a reservoir's computational performance.}

\textcolor{black}{Motivated by these findings, we study a complementary property that we call \textit{reservoir expressivity}. We ask whether different forms of diversity in reservoir responses are associated with forecasting accuracy. To investigate this question, we introduce four measures of response diversity--spatial, rate, spectral, and rank diversity--that help quantify the heterogeneity and effective dimensionality of reservoir responses. Unlike consistency, which measures the responses' dependence on initial conditions, these measures characterize the geometric and temporal variation of the responses themselves (see Equations \eqref{eq:D2}--\eqref{eq:D4}).}

We evaluate consistency and the four response-diversity measures on the Lorenz, R\"ossler, and Thomas attractors across a broad range of spectral-scaling and thinning parameters. In these experiments, consistency appears to be a necessary condition for highly predictive reservoirs but it does not by itself distinguish the regions of parameter space that yield highly accurate forecasting. In contrast, \textcolor{black}{the diversity measures provide a more nuanced picture, with each capturing a different aspect of the reservoir response.} Together they help to identify \textcolor{black}{two recurring high-accuracy regions shared by all three systems} (see, for instance, Figure~\ref{fig:11}(a)). The first \textcolor{black}{is} the classical regime, characterized by relatively small spectral radius and high connectivity, whereas the second \textcolor{black}{is a thinned regime}, characterized by sparse connectivity together with large spectral radius. \textcolor{black}{Although two high-accuracy regimes are shared across the systems, R\"ossler exhibits an additional high-performance island at high spectral radius and moderate thinning, absent in the Lorenz and Thomas attractors (Figure~\ref{fig:11.0}). The different regimes} suggest that a balance between stability and expressivity can be achieved through different reservoir architectures (see Figure \ref{fig:8}).

To provide theoretical guarantees for both stability- and diversity-based measures, we prove two \textcolor{black}{related results involving the reservoir's interaction matrix $\mathbf{A}$}. First, we derive a contraction bound that provides a sufficient condition for consistency by showing that reservoir trajectories driven by identical inputs converge whenever the \textcolor{black}{reservoir's effective gain} 
\begin{equation}
\textcolor{black}{\mathcal{G}=\rho\|\mathbf{A}\|_2}
\end{equation}
is sufficiently small (see Theorem~\ref{thm:contraction} and Corollary~\ref{cor:consistency}). Second, we show that if the \textcolor{black}{network's effective connectivity} 
\begin{equation}
\textcolor{black}{\mathcal{C} = \rho s_{\min}(\mathbf{A}),}
\end{equation}
\textcolor{black}{is large enough, where $s_{min}(A)$} is the minimal row sum of $A$, then the reservoir's responses become increasingly homogeneous causing the reservoir's diversity to collapse to zero \textcolor{black}{for trajectories initialized within the saturation region} (see Theorem~\ref{thm:3} and Corollary~\ref{cor:collapse}).

\textcolor{black}{The reservoir's effective gain $\mathcal{G}=\rho\|\mathbf{A}\|_2$ combines the interaction strength of the network's spectral scaling $\rho$ with the Euclidean norm of the interaction matrix while its effective connectivity $\mathcal{C}=\rho s_{min}(\mathbf{A})$ combines this interaction strength with a proxy for the network's sparsity. As $\|\mathbf{A}\|_2\geq s_{min}(\mathbf{A})$ our two theoretical results are related in the following way: for $s_{min}(\mathbf{A})\neq0$, if $\rho$ is small enough then we are guaranteed reservoir consistency, if it is large enough we have diversity collapse.} 

The paper is organized as follows. Section~\ref{rescomp} introduces the reservoir model and prediction tasks. Section~\ref{sec:prox} develops the contraction analysis \textcolor{black}{introducing effective gain and its impact on reservoir consistency}. It then introduces response diversity, effective connectivity and its impact on reservoir expressivity, i.e. diversity collapse. Section~\ref{nets} studies reservoir thinning and the interplay between consistency, diversity, and forecasting performance. This analysis identifies both the classical regime and the previously unknown thinned regime of high prediction accuracy. Section~\ref{sec:conc} summarizes the main results and discusses implications for reservoir design in chaotic forecasting.

\section{\label{rescomp} Reservoir Computing}
Reservoir computing is a machine-learning framework for modeling and forecasting time-dependent processes \cite{Tanaka2019}. Given an input signal \(\mathbf{u}(t)\in\mathbb{R}^m\) observed over the interval \(t\in[0,T]\), the goal is to construct a predictor capable of accurately estimating future values of the signal beyond the training horizon \(T>0\). This procedure can be naturally divided into three stages, referred to here as \textit{processing}, \textit{aggregation}, and \textit{prediction}.

\begin{figure}
    \centering
    \includegraphics[width=0.975\columnwidth]{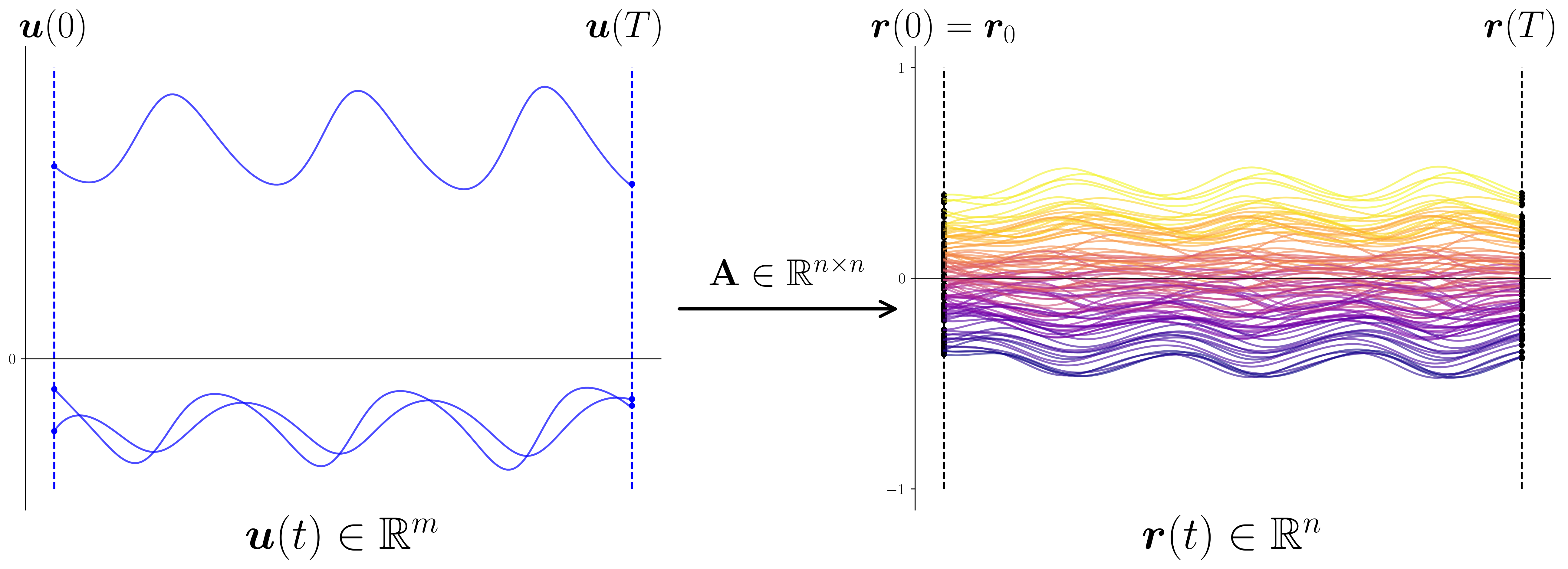}
    \caption{\textbf{Reservoir Processing:} A reservoir computer is \textit{trained} by first driving the nodes of its network by an input-signal $\mathbf{u}(t)\in\mathbb{R}^m$ (left) over the time interval $t\in[0,T]$. The network processes the input resulting in the reservoir \textit{response} $\mathbf{r}(t)\in\mathbb{R}^n$ over the same time interval (right) using Equation \eqref{eq:1}.}
    \label{fig:train}
\end{figure}

During the processing stage, the input signal $\mathbf{u}(t)\in\mathbb{R}^m$ drives the network over the training interval $t\in[0,T]$. The state of the reservoir evolves according to the differential equation
\begin{equation}\label{eq:1}
\frac{d}{dt}\mathbf{r}(t)=\gamma\left[-\mathbf{r}(t)+\tanh\!\big(\rho\mathbf{A}\mathbf{r}(t)+\sigma\mathbf{W}_{\mathrm{in}}\mathbf{u}(t)\big)\right],
\end{equation}
for \(t\in[0,T]\), where \(\mathbf{r}(t)\in\mathbb{R}^n\) denotes the state of the \(n\) reservoir nodes at time \(t\). The function \(\tanh(\cdot)\) is applied element-wise, \textcolor{black}{and $\gamma>0$, $\rho\geq 0$, and $\sigma\geq 0$ are reservoir parameters. The matrix $\mathbf{A}\in\mathbb{R}_{\geq 0}^{n\times n}$ denotes the reservoir's interaction matrix, where $A_{ij}$ represents the coupling strength from node $j$ to node $i$.} 

\textcolor{black}{Since the spectral radius of \(\text{rad}(\rho\mathbf{A})=\rho\cdot\text{rad}(\mathbf{A})\) we refer to \(\rho\) as the \emph{spectral scaling} of the reservoir.} The matrix \(\mathbf{W}_{\mathrm{in}}\in\mathbb{R}^{n\times m}\) is a fixed input mapping that distributes the \(m\)-dimensional signal \(\mathbf{u}(t)\) across the reservoir nodes. Following common practice, its entries are chosen independently and uniformly at random according to
$[\mathbf{W}_{\mathrm{in}}]_{ij}\sim U(-1,1)$. The training signal \(\mathbf{u}(t)\) drives the reservoir dynamics over the interval \(t\in[0,T]\), and the resulting response is given by the solution \(\mathbf{r}(t)\) (see Figure~\ref{fig:train}).

\begin{figure}[h]
    \centering
    \includegraphics[width=0.975\columnwidth]{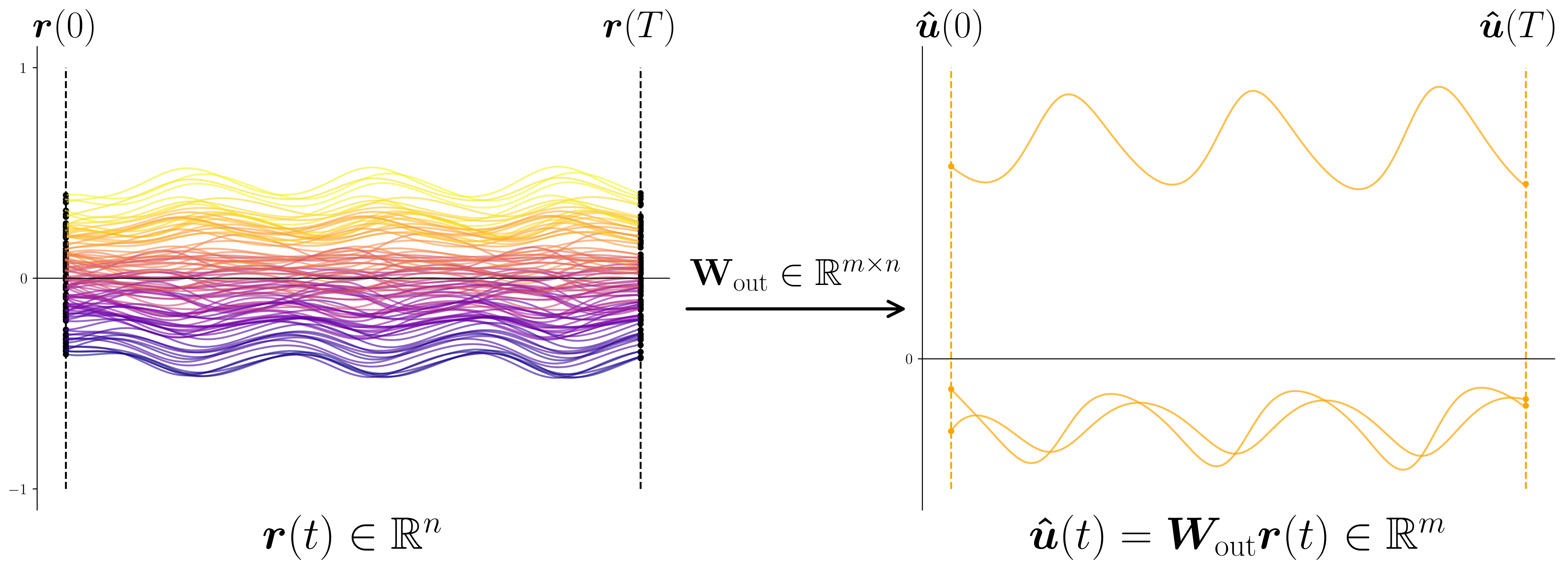}
    \caption{\textbf{Response Aggregation:} The response vector $\mathbf{r}(t)\in\mathbb{R}^n$ (left) is aggregated by determining the matrix $\mathbf{W}_{\text{out}}\in\mathbb{R}^{m\times n}$ that minimizes the sum in Equation \eqref{eq:2}. The result is the aggregated response vector $\hat{\mathbf{u}}(t)=\mathbf{W}_{\text{out}}\mathbf{r}(t)\in\mathbb{R}^m$ (right) that best approximates the input-signal $\mathbf{u}(t)$ for $t\in[0,T]$.}
    \label{fig:aggregate}
\end{figure}

The second stage of reservoir computing is the aggregation of the reservoir responses. To aggregate the reservoir responses, the training interval \([0,T]\) is discretized into equally spaced time-steps \(\{t_\ell\}_{\ell=0}^L\), where \(t_\ell=\ell\tau\) and \(L\tau=T\). Using the sampled reservoir states \(\mathbf{r}(t_\ell)\) and training data \(\mathbf{u}(t_\ell)\), the \textit{readout matrix} \(\mathbf{W}_{\mathrm{out}}\in\mathbb{R}^{m\times n}\) is obtained by solving the regularized least-squares problem 
\begin{equation}\label{eq:2} 
\mathbf{W}_{\mathrm{out}} = \underset{\mathbf{W}\in\mathbb{R}^{m\times n}}{\operatorname*{argmin}} \left[ \sum_{\ell=0}^{L} \left\| \mathbf{W}\mathbf{r}(t_\ell)-\mathbf{u}(t_\ell) \right\|_2^2 + \alpha\|\mathbf{W}\|_F^2 \right]. 
\end{equation} 
The regularization parameter \(\alpha>0\) penalizes large readout weights and helps prevent overfitting. The resulting matrix \(\mathbf{W}_{\mathrm{out}}\) is the reservoir's output layer, which provides the optimal linear mapping from reservoir states to the training signal in the least-squares sense. The readout matrix \(\mathbf{W}_{\mathrm{out}}\in\mathbb{R}^{m\times n}\) is used to reconstruct the input signal from reservoir responses via $\hat{\mathbf{u}}(t)=\mathbf{W}_{\mathrm{out}}\mathbf{r}(t)$, (see Figure~\ref{fig:aggregate}).

\begin{figure}[h]
    \centering
    \includegraphics[width=0.975\columnwidth]{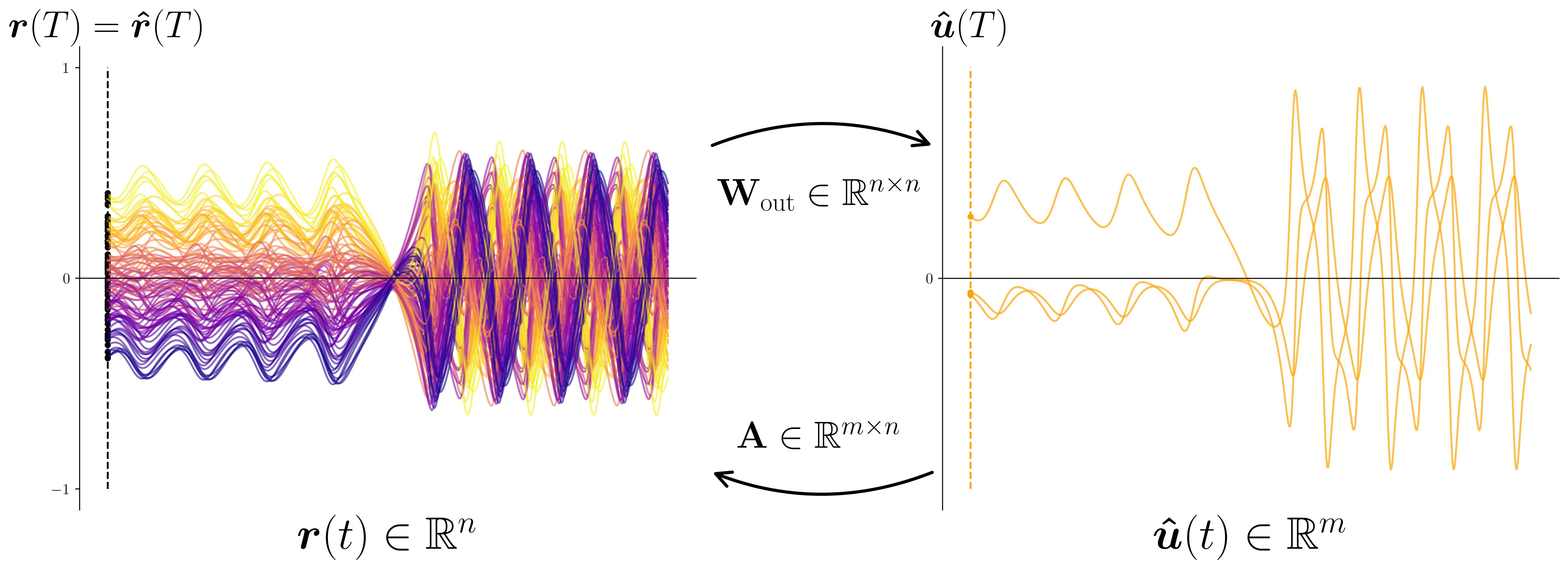}
    \caption{\textbf{Reservoir Prediction:} Replacing the input-signal $\mathbf{u}(t)$ in Equation \eqref{eq:1} by the aggregate response vector $\hat{\mathbf{u}}(t)$ results in the trained reservoir given by Equation \eqref{eq:3}. The output $\hat{\mathbf{r}}(t)\in\mathbb{R}^n$ (left) determines the predicted time series $\hat{\mathbf{u}}(t)=\mathbf{W}_{\text{out}}\hat{\mathbf{r}}(t)$ (right) that can be compared to the true time-series $\mathbf{u}(t)$.}
    \label{fig:predict}
\end{figure}

The final stage of reservoir computing is prediction. \textcolor{black}{For forecasting, an \emph{autoregressive, closed-loop} method is used: for $t>T$, the true signal no longer drives the reservoir; instead, the reservoir is driven by its own predicted output, $\hat{\mathbf{u}}(t)=\mathbf{W}_{\mathrm{out}}\hat{\mathbf{r}}(t).$} Substituting this expression into Equation~\eqref{eq:1} yields the autonomous system
\begin{equation}\label{eq:3}
\frac{d}{dt}\hat{\mathbf{r}}(t)=\gamma\left[-\hat{\mathbf{r}}(t)+\tanh\!\big([\rho\mathbf{A}+\sigma\mathbf{W}_{\mathrm{in}}\mathbf{W}_{\mathrm{out}}]\hat{\mathbf{r}}(t)\big)\right],
\end{equation}
which we refer to as the \emph{trained system} (otherwise referred to as the \textit{closed-loop system}). To generate forecasts, the trained system is initialized with the final reservoir state from the training interval, \(\hat{\mathbf{r}}(T)=\mathbf{r}(T)\). The resulting trajectory \(\hat{\mathbf{r}}(t)\) for \(t>T\) is then mapped to the predicted signal $\hat{\mathbf{u}}(t)=\mathbf{W}_{\mathrm{out}}\hat{\mathbf{r}}(t)$, yielding forecasts of the original time series for all future times (see Figure~\ref{fig:predict}).

\textcolor{black}{We measure the accuracy of the closed-loop forecast $\hat{\mathbf{u}}(t)$ using its valid prediction time.}

\begin{definition}\textbf{(Valid Prediction Time)}
Given the input-signal $\mathbf{u}(t)$ for $t\in[0,T]$ and \textit{tolerance} $\epsilon>0$ the predicted time-series $\hat{\mathbf{u}}(t)$ has the \textit{valid prediction time} (VPT) of $t_*=T_*-T$ where 
\begin{equation}\label{eq:VPT}
T_*=\inf_{t>T}\{\|\hat{\mathbf{u}}(t)-\mathbf{u}(t)\|_N>\epsilon\}.
\end{equation}
That is, \(T_*\) is the first time after time $T$ at which the prediction error exceeds the tolerance \(\epsilon\) in Equation \eqref{eq:VPT}. To define the norm $\|\cdot\|_N$ let \(\sigma_i\) be the sample standard deviation of the \(i\)th coordinate of \(\mathbf{u}(t)\) for $t\in[0,T]$. Let $S=\mathrm{diag}(\sigma_1,\ldots, \sigma_m)$ be the diagonal matrix of standard deviations. Then the NRMSE at time $t$ is
    \[
    \|\hat{\mathbf{u}}(t)-\mathbf{u}(t)\|_N=\frac{1}{\sqrt{m}}\|S^{-1}(\hat{\mathbf{u}}(t)-\mathbf{u}(t))\|_2.
    \] 
\end{definition} 

\begin{figure*}
    \begin{tabular}{cc}
    \begin{overpic}[scale=.23]{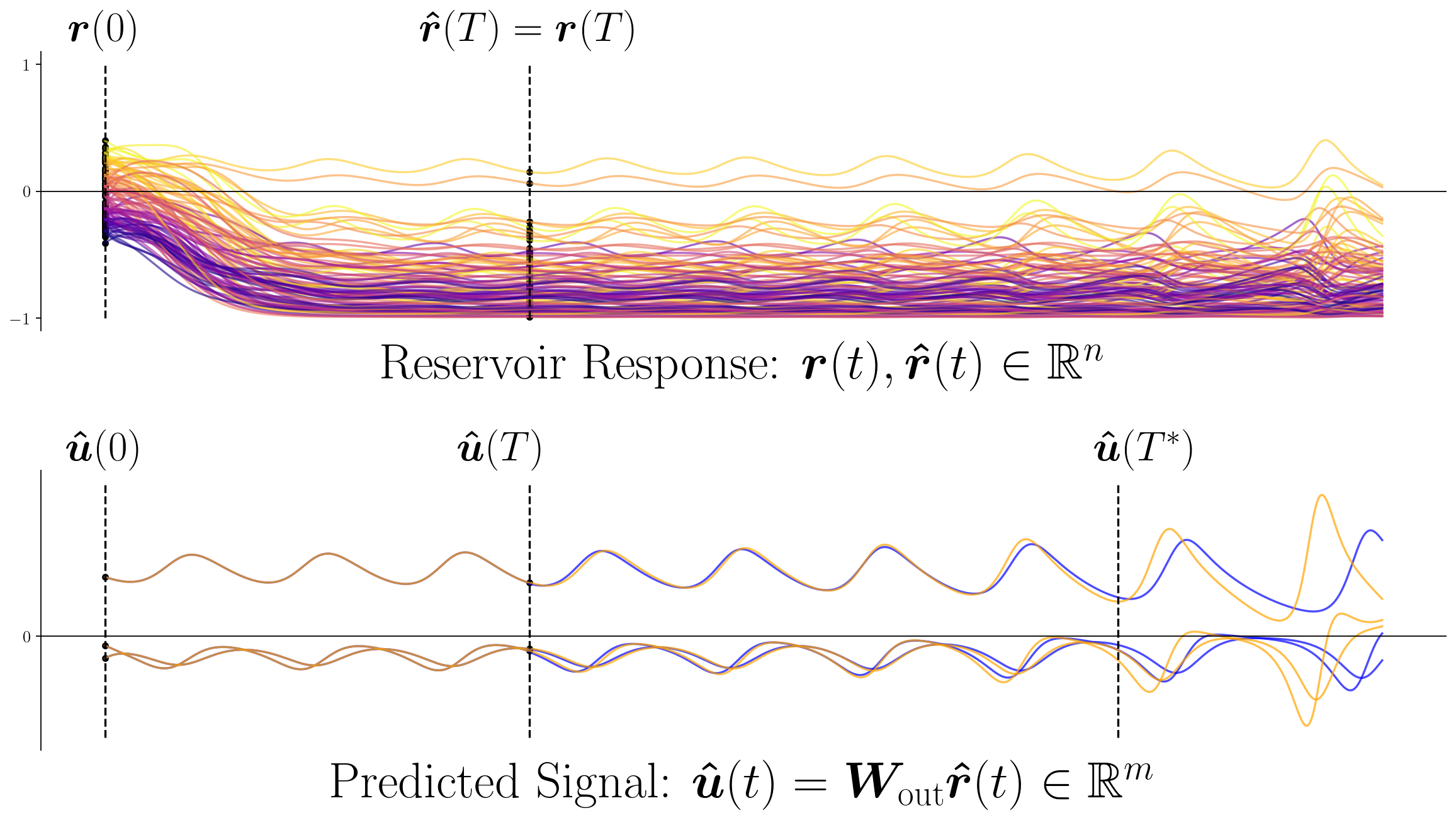}
    \end{overpic} 
    &
    \begin{overpic}[scale=.23]{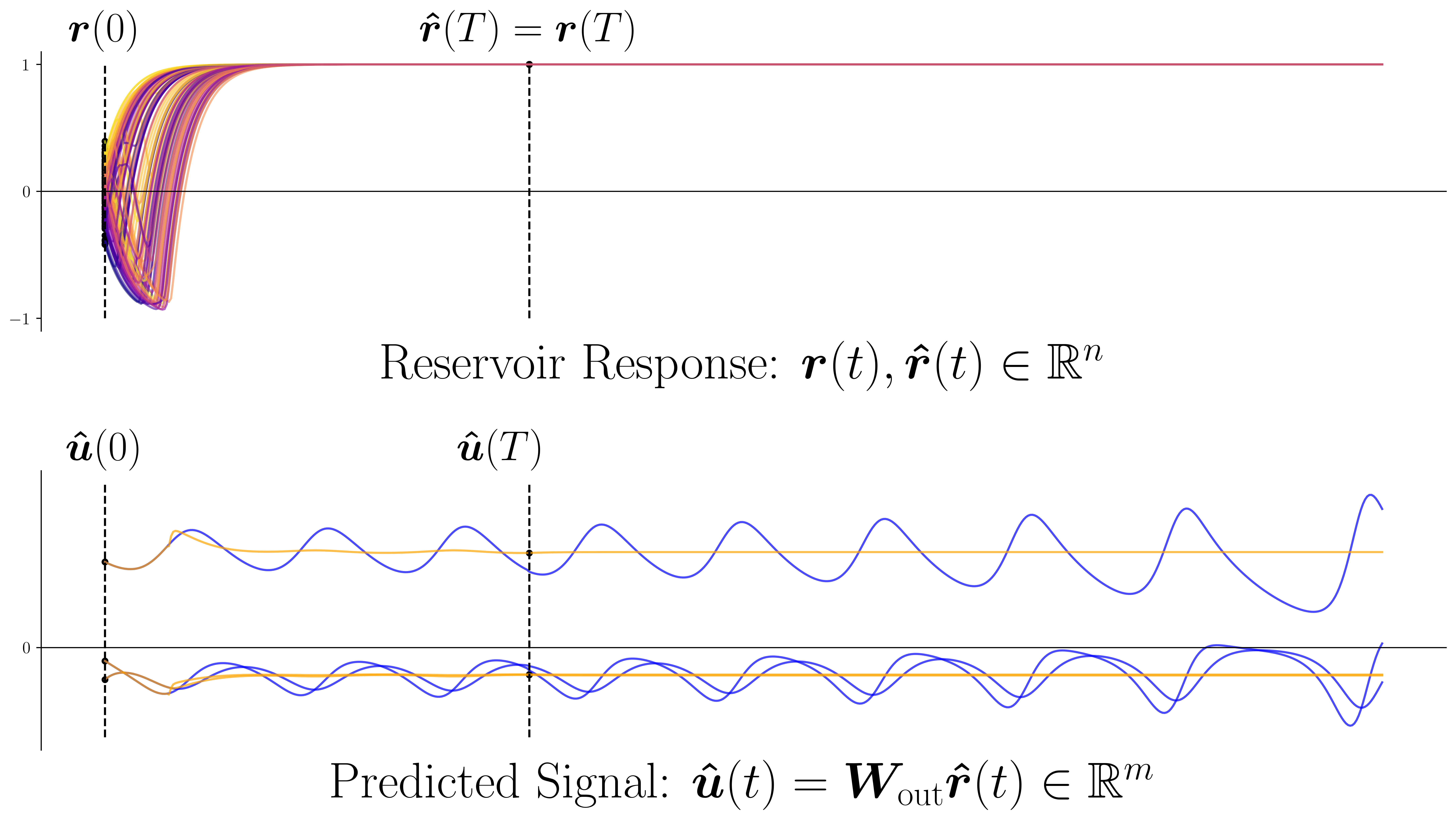}
    \end{overpic}
    \end{tabular}
\caption{Top Left: Reservoir responses \(\mathbf{r}(t)\) for $t\in[0,T]$ and its continuation \(\hat{\mathbf{r}}(t)\) for $t>T$ from Example~\ref{ex:1} with \(\textcolor{black}{\rho=1.5}\). Bottom Left: Predicted response \(\hat{\mathbf{u}}(t)\in\mathbb{R}^3\) (yellow) compared with the true signal \(\mathbf{u}(t)\in\mathbb{R}^3\) (blue). Top Right: Near identical reservoir responses for the same reservoir but with a scaled spectral radius of \(\rho=25\). Bottom Right: Corresponding predicted output (yellow) and true signal (blue). The valid prediction times are \textcolor{black}{\(t_*=2.76\)} for the first reservoir and \(t_*=0.0\) for the second.}\label{fig:4}
\end{figure*} 

\section{Proxies for Reservoir Accuracy: Consistency and Diversity}\label{sec:prox}

A reservoir is considered trained once the matrix $\mathbf{W}_{out}\in\mathbb{R}^{m\times n}$ is found that minimizes the right-hand side of Equation \eqref{eq:2} via Tikhonov regularization. This amounts to finding the optimal linear combination of the responses 
\[
\mathbf{r}(t)=
\begin{bmatrix}
r_1(t)\\
\vdots\\
r_n(t)
\end{bmatrix}\in\mathbb{R}^n
\]
that best approximates the original training signal $\mathbf{u}(t)\in\mathbb{R}^m$ on $t\in[0,T]$. The quality of this approximation depends critically on the expressive capacity of the reservoir responses. If the responses are either (i) too homogeneous or (ii) poorly aligned with the structure of the target signal, then no linear combination can accurately represent the training data over extended time intervals. This limitation is particularly significant when the target dynamics exhibit sensitive dependence on initial conditions and complex temporal structure, as in chaotic systems.

In this paper we consider prediction tasks where $\mathbf{u}(t)\in\mathbb{R}^3$ is generated from the Lorenz attractor, defined by
\begin{align}\label{eq:chaos1}
\begin{split}
dx/dt&=10(y-x)\\
dy/dt&=x(28-z)-y\\
dz/dt&=xy-8z/3;
\end{split}
\end{align}
where parameters are chosen to produce chaotic dynamics \cite{Lorenz1962}.

We interpret the predicted time series \(\hat{\mathbf{u}}(t)\) as a forecast of the future evolution of the input signal \(\mathbf{u}(t)\). Owing to the chaotic nature of the Lorenz attractor, accurate forecasts are typically limited to short time horizons. Accordingly, we evaluate performance using \textit{valid prediction time} (VPT), quantifying the duration for which a trained reservoir accurately reproduces the dynamics of a trajectory $\mathbf{u}(t)$ on the Lorenz attractor.

\begin{example}\label{ex:1} Let \(\mathbf{u}(t)\in\mathbb{R}^3\), \(t\in[0,2]\), denote a trajectory on the Lorenz attractor, shown in blue in Figure~\ref{fig:4} (bottom panels). The reservoir's internal network is given by a random digraph with \(n=100\) nodes, with probability $p=0.05$ of a directed edge forming between any two distinct nodes. \textcolor{black}{The network is then scaled to have spectral radius one so that $\text{rad}(\rho\mathbf{A})=\rho$.} 

For parameters \(\gamma=10\), \(\textcolor{black}{\rho=1.5}\), and \(\sigma=0.014\), the resulting reservoir state \(\mathbf{r}(t)\in\mathbb{R}^{100}\) over \(t\in[0,8]\) is shown in Figure~\ref{fig:4} (top left). The readout matrix \(\mathbf{W}_{\mathrm{out}}\) is computed using Tikhonov regularization with \(\alpha=2\times10^{-8}\), yielding the predicted trajectory \(\hat{\mathbf{u}}(t)\). We note that these parameters are effectively taken from other literature with a similar setup to our own \cite{lu2018attractor}. The prediction is then compared with the true signal \(\mathbf{u}(t)\) on \(t\in[2,8]\) where it achieves a valid prediction time of \(t_*=2.76\) for tolerance \(\epsilon=5\) (left bottom).

Keeping all other parameters fixed but raising the spectral radius to \(\rho=25\) produces the reservoir dynamics shown in Figure~\ref{fig:4} (right panels). In this case, the prediction quality decreases substantially, with a valid prediction time of \(t_*=0.0\) under the same tolerance.  
\end{example}

\begin{figure*}
    \begin{tabular}{cc}
    \begin{overpic}[scale=.375]{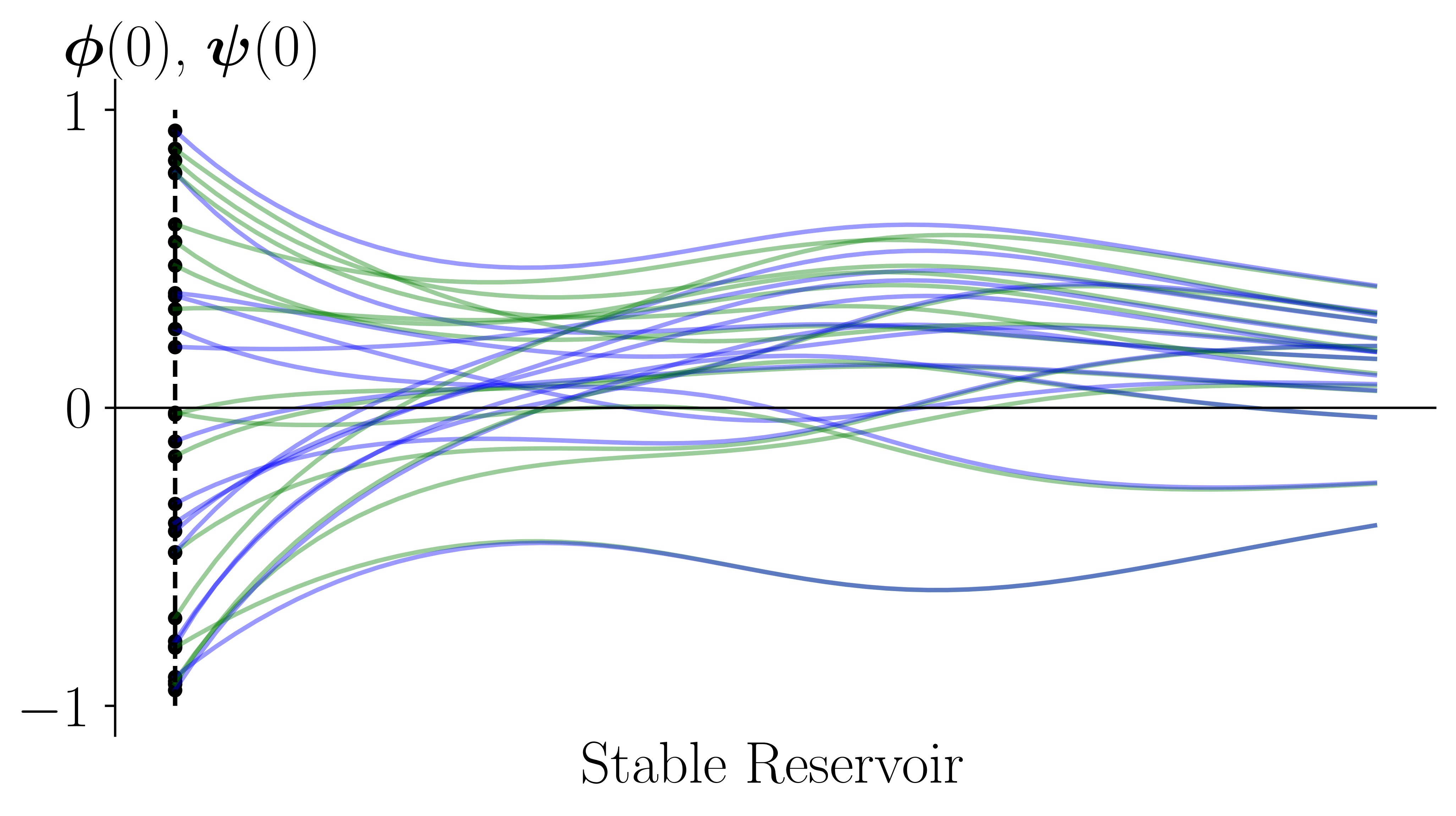}
    \end{overpic} & 
    \hspace{0.75cm}
    \begin{overpic}[scale=.375]{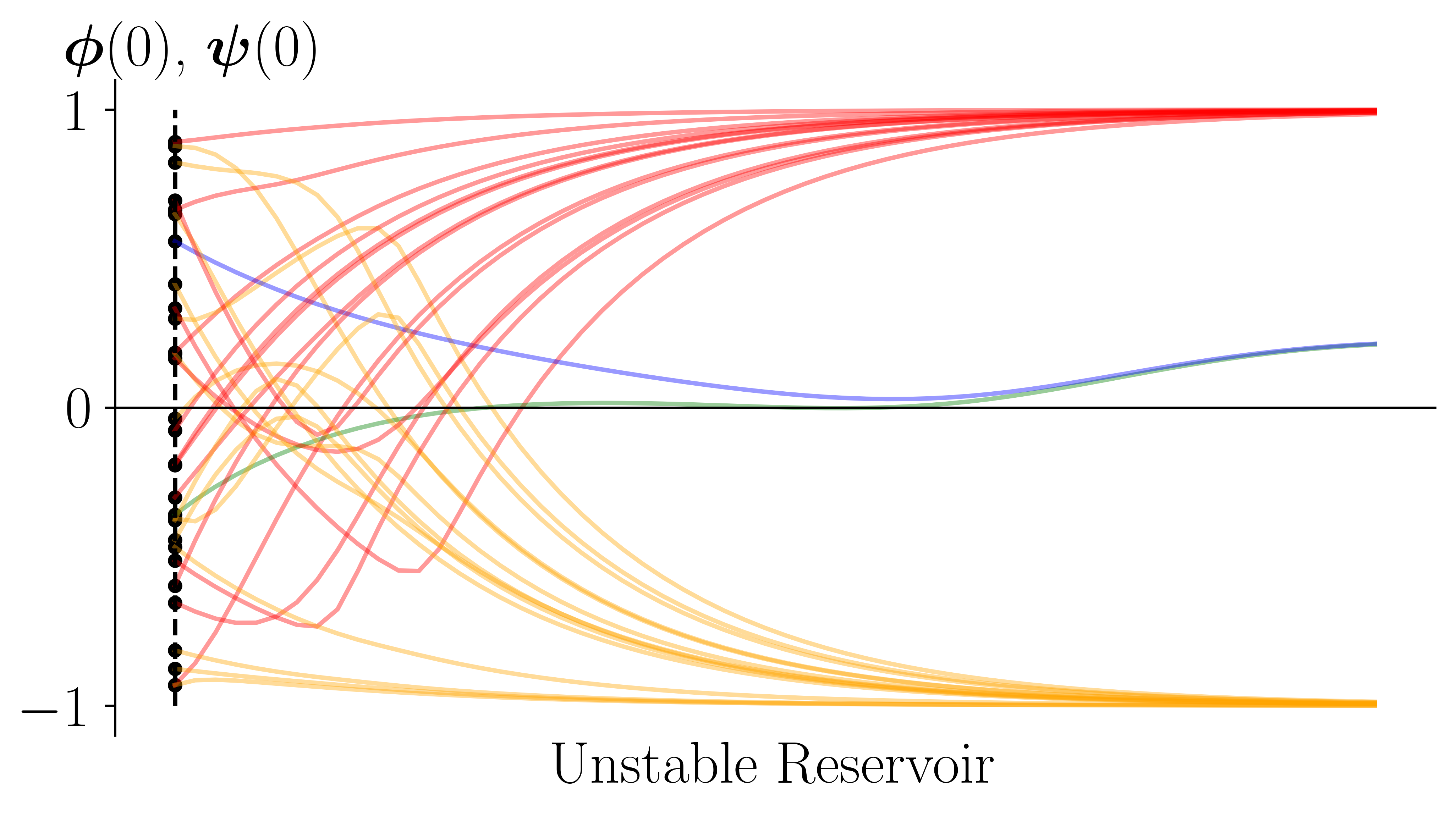}
    \end{overpic}
    \end{tabular}
\caption{Left: Reservoir responses $\phi(t)$ and $\psi(t)$ for two different initial conditions are shown, illustrating consistent dynamics in which trajectories converge over time. The convergent trajectories are shown in green and blue, respectively. Right: Reservoir responses for a different system but with the same initial conditions, which exhibits a loss of consistency where most trajectories remain dependent on initial conditions and do not converge. The divergent trajectories are shown in red and yellow, respectively. In both panels, the input signal \(\mathbf{u}(t)\) is identical across runs.}\label{fig:5}
\end{figure*} 

Example~\ref{ex:1} illustrates the effect of the \textcolor{black}{spectral scaling} \(\rho\) on reservoir prediction accuracy. For a large \textcolor{black}{spectral scaling} \(\rho=25\), the reservoir states \(\mathbf{r}(t)\) become nearly homogeneous and asymptotically flat, resulting in a readout \(\hat{\mathbf{u}}(t)=\mathbf{W}_{\mathrm{out}}\mathbf{r}(t)\) that is approximately constant in time. This leads to an extremely small valid prediction time (VPT). In contrast, for the smaller spectral radius \(\textcolor{black}{\rho=1.5}\), the reservoir states exhibit greater dynamical diversity, yielding a substantially larger VPT (see Figure~\ref{fig:4}, right and left panels, respectively).

This observation suggests that prediction performance is closely linked to the structure of the reservoir responses. The present work focuses on how spectral and topological properties of the reservoir shape these responses. The underlying premise is that more expressive reservoir responses lead to improved predictive performance.

Within this framework, reservoir consistency is a key property of the reservoir responses and serves as a first diagnostic indicator of predictive capacity. It quantifies the extent to which reservoir states are reproducible under repeated runs driven by the same input signal $\mathbf{u}(t)$, and the degree to which they are independent of initial conditions. This notion is closely related to the echo state property, which requires that the influence of initial conditions asymptotically vanishes so that reservoir states become uniquely determined by the driving input and reservoir dynamics alone. The echo state property is therefore commonly regarded as a fundamental prerequisite for reservoir computing, as it ensures that the reservoir response is governed asymptotically by the input history rather than by its initial state \cite{Lukosevicius2009,Jaeger2012,Manjunath2013}.

Here we introduce a second complementary property of the reservoir responses, which we refer to as \emph{diversity} (see Equations~\eqref{eq:D1}--\eqref{eq:D4}). Diversity is designed to capture the extent to which the reservoir avoids homogeneous or low-dimensional responses, thereby ensuring that the reservoir responses remain sufficiently expressive to create an accurate reconstruction of the target signal. In particular, it addresses the degeneracy in which reservoir responses become overly similar and thus incapable of representing the structure of the input via linear combinations. In the following sections, we formalize both reservoir consistency and response diversity, and investigate how these quantities depend on the spectral and topological structure of the reservoir's internal network.

\subsection{Consistency}
As mentioned, a property traditionally associated with effective reservoirs is \emph{consistency}. It quantifies the sensitivity of the reservoir response to initial conditions under a fixed input signal \(\mathbf{u}(t)\). Informally, a reservoir is consistent if trajectories originating from different initial states but driven by the same input converge asymptotically.

Consistency is important because it removes dependence on arbitrary initial conditions, making the reservoir state effectively determined by the input signal alone. To quantify this property, let $\phi(t),\psi(t)\in\mathbb{R}^n$ denote two reservoir responses over the interval $t\in[0,T]$. We define their \textit{similarity} using the average Pearson correlation across reservoir nodes:
\begin{equation}\label{eq:consistency}
\Gamma(T)=\frac{1}{nT}\sum_{i=1}^n\int_{0}^T\frac{(\phi_i(t)-\bar{\phi}_{i,T})(\psi_i(t)-\bar{\psi}_{i,T})}{\sigma_T(\phi_i)\sigma_T(\psi_i)}dt
\end{equation}
where $\bar{\phi}_{i,T}$ and $\sigma_T(\phi_i)$ denote the temporal mean and standard deviation of $\phi_i(t)$ over $[0,T]$, respectively, and similarly for $\psi_i(t)$.

\begin{definition}\textbf{(Consistency Property)}
    The untrained reservoir \eqref{eq:1} is said to be \textit{consistent} on the interval $[0,T]$ if $$\Gamma(T)\approx 1$$ for any two responses $\phi(t)$ and $\psi(t)$ generated from different initial conditions under the same input signal $\mathbf{u}(t)$.
\end{definition}

\textcolor{black}{Figure~\ref{fig:5} illustrates this measure of consistency. For a fixed input signal, we compare reservoir responses generated from different initial states using the Pearson correlation coefficient. A high coefficient indicates that the responses have similar temporal variation, whereas a low coefficient indicates that their temporal patterns differ. We note that high correlation does not, by itself, imply that the responses converge or become identical, since Pearson correlation is invariant under positive affine transformations.}

To study consistency rigorously, we work in the asymptotic regime $T\to\infty$, allowing transient effects to decay. Accordingly, we assume that the temporal mean and standard deviation of each reservoir response converge as the training interval grows. More precisely, for a response vector $\phi(t)\in\mathbb{R}^n$ on $t\in[0,T]$, we say the asymptotic average and asymptotic standard deviation \textit{exist} if
\[
\lim_{T\rightarrow\infty}\bar{\phi}(T)=\bar{\phi}_\infty
\quad\text{and}\quad
\lim_{T\rightarrow\infty}\sigma_T(\phi)=\sigma(\phi_\infty)
\]
for some vectors $\bar{\phi}_\infty$, $\sigma(\phi_\infty)\in\mathbb{R}^n$. If both limits exist and $\sigma(\phi_\infty)>0$ for all reservoir responses, we say the reservoir has \textit{asymptotic response statistics}.

With this setup, we study the evolution of differences between \emph{replica trajectories} driven by the same input signal but initialized from different initial conditions. The following result establishes a sufficient contraction-based condition for consistency of the reservoir system \eqref{eq:1}, together with an explicit exponential convergence rate determined by the system parameters.

\begin{theorem}\textbf{(Replica Contraction Bound)}\label{thm:contraction}
Let $\phi(t)$ and $\psi(t)$ be solutions of the reservoir system \textcolor{black}{in \eqref{eq:1}} driven by the same input $\textbf{u}(t)$ over $[0, T]$, with distinct initial conditions\textcolor{black}{, where $\mathbf{A}\in\mathbb{R}_{\geq 0}^{n\times n}$}. Then the replica difference $\textbf{d}(t) = \phi(t) - \psi(t)$ satisfies
\begin{equation}\label{eq:bound}
\|\textbf{d}(t)\|^2_2 \leq \|\textbf{d}(0)\|^2_2 \exp\big(2\gamma(\rho\|\mathbf{A}\|_2 - 1)t\big).
\end{equation}
\end{theorem}

\begin{proof}
Let $\phi(t)$ and $\psi(t)$ be two solutions of \eqref{eq:1} driven by the input $\textbf{u}(t)$ with initial conditions $\phi(0), \psi(0) \in \mathbb{R}^n$ where $\textbf{d}(t) := \phi(t) - \psi(t)$. Define
\[
F(\textbf{r},t) := \tanh\big(\rho \mathbf{A} \textbf{r} + \sigma W_{\text{in}} \textbf{u}(t)\big).
\]
Then
\[
\frac{d}{dt}\textbf{d}(t) = \gamma\big(-\textbf{d}(t) + F(\phi(t),t) - F(\psi(t),t)\big).
\]

Differentiating the squared norm gives
\begin{align*}
\frac{d}{dt}\|\textbf{d}(t)\|^2_2 
&= 2\langle \textbf{d}(t), \frac{d}{dt}\textbf{d}(t) \rangle\\
&= 2\gamma \langle \textbf{d}(t), -\textbf{d}(t) + F(\phi,t) - F(\psi,t) \rangle \\
&= -2\gamma \|\textbf{d}(t)\|^2_2 + 2\gamma \langle \textbf{d}(t), F(\phi,t) - F(\psi,t) \rangle.
\end{align*}
    
Using Cauchy--Schwarz and the Lipschitz continuity of $\tanh(\cdot)$, we obtain
\[
\|F(\phi,t) - F(\psi,t)\|_2 \le \|\rho A (\phi - \psi)\|_2 \le \rho \|\mathbf{A}\|_2 \|\textbf{d}(t)\|_2.
\]
Therefore,
\begin{align*}
\frac{d}{dt}\|\textbf{d}(t)\|^2_2
&\le -2\gamma \|\textbf{d}(t)\|^2_2 + 2\gamma \|\textbf{d}(t)\|_2 \cdot \|F(\phi,t) - F(\psi,t)\|_2 \\
&\le -2\gamma \|\textbf{d}(t)\|^2_2 + 2\gamma \rho \|\mathbf{A}\|_2 \|\textbf{d}(t)\|^2_2 \\
&= 2\gamma(\rho \|\mathbf{A}\| - 1)\|\textbf{d}(t)\|^2_2.
\end{align*}

Applying Grönwall’s inequality yields
\[
\|\textbf{d}(t)\|^2 \le \|\textbf{d}(0)\|^2 \exp\big(2\gamma(\rho \|\mathbf{A}\| - 1)t\big),
\]
which completes the proof.
\end{proof}

\textcolor{black}{The quantity  
\begin{equation}
\mathcal{G}(\mathbf{A})=\rho\|\mathbf{A}\|_2
\end{equation}
in the exponent of Equation \eqref{eq:bound} is referred to as the \textit{effective gain} of a reservoir as it bounds how much the reservoir can amplify a change in its state before the $\tanh(\cdot)$ is applied. In the following we show that if the effective gain is less than one then we have a consistent reservoir.} 

\begin{corollary}\textbf{(Sufficient Condition for Reservoir Consistency)}
\label{cor:consistency}
Under the assumptions of Theorem~\ref{thm:contraction}, if \textcolor{black}{$\gamma>0$ and the effective gain}
\[
\textcolor{black}{\mathcal{G}(\mathbf{A})=}\rho\|\mathbf{A}\|_2<1,
\]
then for any two reservoir trajectories $\phi(t)$ and $\psi(t)$ driven by the same input signal $\mathbf{u}(t)$,
\[
\|\mathbf{\phi}(t)-\mathbf{\psi}(t)\|\to 0
\qquad \text{as } \quad t\to\infty.
\]
Moreover, if the reservoir has asymptotic statistics then
\[
\Gamma(T)\to 1
\qquad \text{as } \quad T\to\infty.
\]
\end{corollary}

\begin{proof}
If $\textcolor{black}{\mathcal{G}(\mathbf{A})}=\rho \|\mathbf{A}\| < 1$, then the exponent in \eqref{eq:bound} is negative. Hence
\[
\|\mathbf{d}(t)\|^2 \le \|\mathbf{d}(0)\|^2 \exp\big(2\gamma(\rho\|\mathbf{A}\| - 1)t\big) \to 0
\quad \text{as } t \to \infty,
\]
which implies $\|\phi(t) - \psi(t)\| \to 0$.

For fixed $i$ let $x_T(t)=\phi_i(t)-\bar{\phi}_{i,T}$, $y_T(t)=\psi_i(t)-\bar{\psi}_{i,T}$, and
\[
\Gamma_i(T)=
\frac{\frac1T\int_0^T x_T(t)y_T(t)\,dt}
{\sigma_T(\phi_i)\sigma_T(\psi_i)}.
\]
Using
\[
x_T(t)y_T(t)
=
\frac12\left(x_T(t)^2+y_T(t)^2-(x_T(t)-y_T(t))^2\right),
\]
we obtain
\[
\Gamma_i(T)=
\frac{
\sigma_T(\phi_i)^2+\sigma_T(\psi_i)^2
-\frac1T\int_0^T |x_T(t)-y_T(t)|^2\,dt
}
{2\sigma_T(\phi_i)\sigma_T(\psi_i)}.
\]
Since $\phi_i(t)-\psi_i(t)\to 0$ exponentially and the reservoir states are bounded, this implies
\[
\frac1T\int_0^T |\phi_i(t)-\psi_i(t)|^2\,dt \to 0.
\]
Also,
\[
|\bar{\phi}_{i,T}-\bar{\psi}_{i,T}|^2
\le
\frac1T\int_0^T |\phi_i(t)-\psi_i(t)|^2\,dt
\to 0,
\]
so
\[
\frac1T\int_0^T |x_T(t)-y_T(t)|^2\,dt \to 0.
\]
Therefore $\lim_{T\rightarrow\infty}\sigma_T(\phi_i)=\lim_{T\rightarrow\infty}\sigma_T(\psi_i)=\sigma_i$, which, by assumption, is positive. Thus,
\[
\Gamma_i(T)\to
\frac{\sigma_i^2+\sigma_i^2}{2\sigma_i\sigma_i}
=1.
\]
Averaging over nodes gives
\[
\lim_{T\to\infty}\Gamma(T)
=
\lim_{T\to\infty}\frac1n\sum_{i=1}^n \Gamma_i(T)
=1.
\]
\end{proof}

\begin{figure}
\centering
\includegraphics[width=0.45\textwidth]{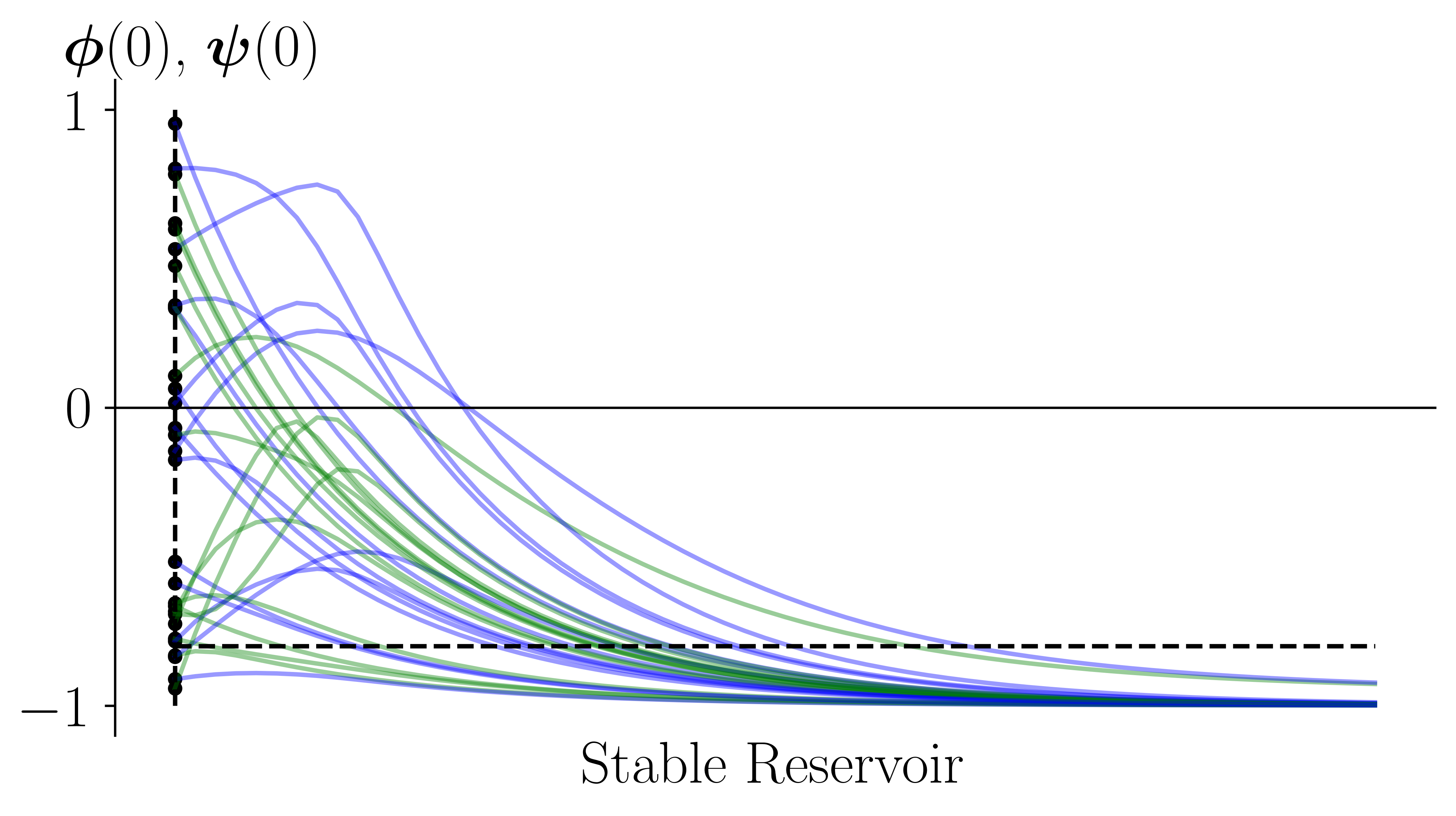}
\caption{Trajectories $\phi(t)$ (green) and $\psi(t)$ (blue) generated from two different initial conditions under a common input signal. Although the reservoir exhibits a strong consistency of $\Gamma(T)=0.972$, responses converge toward nearly identical saturated states, limiting diversity and predictive performance. %Parameters: $n=50$, $\rho=10$, $\gamma=10$, and $\sigma=0.014$.
}
\label{fig:consistency_vpt}
\end{figure}

Corollary~\ref{cor:consistency} provides a sufficient condition for consistency in the reservoir system \eqref{eq:1}. When the \textcolor{black}{effective gain \(\mathcal{G}(\mathbf{A})=\rho\|\mathbf{A}\|<1\)}, differences between replica trajectories decay exponentially, so that the reservoir state asymptotically becomes independent of its initial condition and is determined solely by the driving input. This condition identifies a regime of guaranteed consistency, rather than a sharp boundary in parameter space; it is sufficient but not necessary, and reservoirs may remain consistent even when it is violated (cf. Section~\ref{nets}).

However, consistency alone does not characterize reservoir quality. Although it ensures insensitivity to initial conditions, it does not imply that reservoir responses form informative representations of the driving dynamics. In particular, when \(\rho\) is large, reservoir states can become compressed due to saturation of the hyperbolic tangent's nonlinearity, leading many nodes to evolve toward nearly identical values. Figure~\ref{fig:consistency_vpt} illustrates this effect: despite near-perfect consistency (\(\Gamma(T)=0.972\)), the reservoir exhibits highly redundant responses and therefore a reduced ability to reconstruct the associated Lorenz attractor trajectory. A similar pattern appears in Figure~\ref{fig:4} (right), where comparable consistency yields a substantially lower valid prediction time.

\subsection{Response Diversity}\label{sec:div}
As mentioned above, although consistency is necessary to have stable reservoir dynamics, it does not by itself guarantee accurate forecasting. Since the output is obtained via a linear combination of the reservoir responses, predictive performance depends on whether the reservoir provides an expressive representation of the underlying dynamics. \textcolor{black}{Strongly correlated responses may make response aggregation ill-conditioned or reduce the effective dimension of the representation, although correlation alone does not rule out accurate reconstruction.}

To address this, we introduce the notion of \emph{response diversity}. Diversity quantifies the extent to which reservoir responses carry distinct information. High-diversity reservoirs generate heterogeneous trajectories whereas low-diversity reservoirs produce more correlated or effectively low-dimensional responses. \textcolor{black}{The four complementary measures we consider are spatial, rate, spectral, and rank diversity, respectively.}

\textcolor{black}{\textbf{Spatial diversity} of the reservoir responses is defined by
\begin{equation}\label{eq:D1}
D_s(\mathbf{r})
=
\frac{1}{T\binom{n}{2}}
\sum_{1\leq i<j\leq n}
\int_0^T
\bigl|\,|r_i(t)|-|r_j(t)|\,\bigr|
\,dt.
\end{equation}
Thus, $D_s$ measures the average difference in response magnitudes across node pairs over time. In Figure~\ref{fig:4} (left), the nonsaturated reservoir with $\rho=1.5$ has $D_s(\mathbf{r})=0.227$. For the nearly saturated reservoir (right) with $\rho=25$, the node responses have more similar magnitudes, and $D_s(\mathbf{r})=0.014$ is much smaller.}

\textcolor{black}{\textbf{Rate diversity} of the reservoir responses is defined by
\begin{equation}\label{eq:D2}
D_r(\mathbf{r}) =
\frac{1}{{T {n\choose 2}}}
\sum_i \sum_{i<j}
\int_0^T
\bigl\|r_i'(t)|-|r_j'(t)|\bigr|
\,dt.
\end{equation}
Rate diversity, similar to spatial diversity, measures the average difference in the magnitude of rates across node pairs over time. In Figure~\ref{fig:4} (left), the nonsaturated reservoir with $\rho=1.5$ has $D_r(\mathbf{r})=.003$. For the nearly saturated reservoir (right) with $\rho=25$, the node responses have much similar magnitudes, and $D_r(\mathbf{r})=.001$.}

\textcolor{black}{\textbf{Spectral diversity} of the reservoir responses is defined by
\begin{equation}\label{eq:D3}
D_\sigma(\mathbf r)
=
\frac{1}{\kappa(R)}
\end{equation}
where $R =
\begin{bmatrix}
\mathbf r(\tau_1) &
\mathbf r(\tau_2) &
\cdots &
\mathbf r(\tau_\ell)
\end{bmatrix}
\in \mathbb{R}^{n \times \ell}$ is the  \textit{sampled reservoir response matrix} over the interval $[0,T]$ and $\kappa(R)$ is its condition number. Low spectral diversity signals a poorly conditioned response matrix, often reflecting redundancy among the sampled responses. In Figure~\ref{fig:4} (left), the nonsaturated reservoir with $\rho=1.5$ has $D_\sigma(R)=0.033$. For the nearly saturated reservoir (right) with $\rho=25$, the node responses have more similar magnitudes, and $D_\sigma(R)=0.024$.}

\textcolor{black}{\textbf{Rank diversity} of the reservoir responses is defined by
\begin{equation}\label{eq:D4}
D_c(\mathbf r)
=
\frac{\|R\|_F^2}{\|R\|_2^2}-1
\end{equation}
where $\|\cdot\|_F$ and $\|\cdot\|_2$ denote the Frobenius and spectral norms, respectively. Rank diversity measures the effective dimensionality of the response matrix. It is defined using a shifted version of the stable rank of $R$, a continuous analogue of matrix rank \cite{Ipsen2025}. It is zero when the responses vary along a single direction and grows as their variation spreads in other directions. In Figure~\ref{fig:4} (left), the nonsaturated reservoir with $\rho=1.5$ has $D_\sigma(R)=0.025$. For the nearly saturated reservoir (right) with $\rho=25$, the node responses are much closer to being linearly dependent, and $D_\sigma(R)=0.002$.}

The measures considered here fall into two broad classes. The first consists of trajectory-based metrics, which quantify differences in the temporal evolution of individual reservoir nodes. \textcolor{black}{These are the spatial and rate diversity measures.} The second consists of response-matrix measures, which capture the geometric and linear-algebraic structure of \(R\). \textcolor{black}{These are the spectral and rank diversity measures.} The trajectory-based metrics primarily reflect node-level heterogeneity, whereas the response-matrix measures are more directly related to the conditioning and effective dimensionality of the reservoir responses.

Each of the diversity measures \eqref{eq:D1}--\eqref{eq:D4} is, by default, taken over the interval $[0,T]$. In what follows we may wish to limit the interval to $[t_0,T]$ for $0<t_0<T$. In this case we write a given diversity score as $D(\mathbf{r},[t_0,T])$ (cf. Corollary \ref{cor:collapse}).

\subsection{Diversity Collapse}
\textcolor{black}{The proposed diversity measures, given in Equations \eqref{eq:D2}--\eqref{eq:D4} provide complementary diagnostics of reservoir response expressivity, with each emphasizing a distinct aspect of reservoir behavior.} When node responses become highly correlated or the responses collapses toward a low-dimensional subspace, all measures deteriorate, a phenomenon we refer to as \emph{diversity collapse}. The reservoir in Figure~\ref{fig:consistency_vpt} provides a representative example: despite strong consistency, many responses converge to nearly identical trajectories, resulting in reduced diversity and poor predictive performance.

The following result identifies a concrete mechanism leading to diversity collapse. When the product of the reservoir's \textcolor{black}{spectral scaling and minimum row sum} is large, saturated states become self-sustaining: once the reservoir enters a neighborhood of the all-ones (all-negative-ones) state, the dynamics keep it there. As this effective connectivity increases, the invariant saturated neighborhood can be made arbitrarily small, causing all diversity measures to collapse.
 
\begin{theorem}\textbf{(Saturation Under High Effective Connectivity)}\label{thm:3}
\textcolor{black}{For the reservoir in Equation~\eqref{eq:1},
assume that $\mathbf{A}\in\mathbb{R}_{\geq 0}^{n\times n}$.
Let
\[
s_{\min}(\mathbf{A}):=\min_i\sum_{j=1}^n A_{ij}
\]
denote the minimum row sum of $\mathbf{A}$.} Assume that, for some $M\ge0$,
\[
(W_{\mathrm{in}}\mathbf u(t))_i \ge -M
\qquad
\text{for all } i=1,\ldots,n
\text{ and } t\ge t_0.
\]
Let $\varepsilon\in(0,1)$ and $K\ge0$ satisfy $2e^{-2K}\le \varepsilon$. \textcolor{black}{If
\begin{equation}\label{eq:comb}
\rho s_{\min}(\mathbf{A})
\ge \frac{K+\sigma M}{1-\varepsilon}.
\end{equation}}
then the saturated region
\textcolor{black}{
\[
\Omega_\varepsilon^+
:=[1-\varepsilon,1]^n
\]}
is forward invariant for $t\ge t_0$.
\end{theorem}

\begin{figure*}
    \begin{tabular}{c}
    \begin{overpic}[scale=.375]{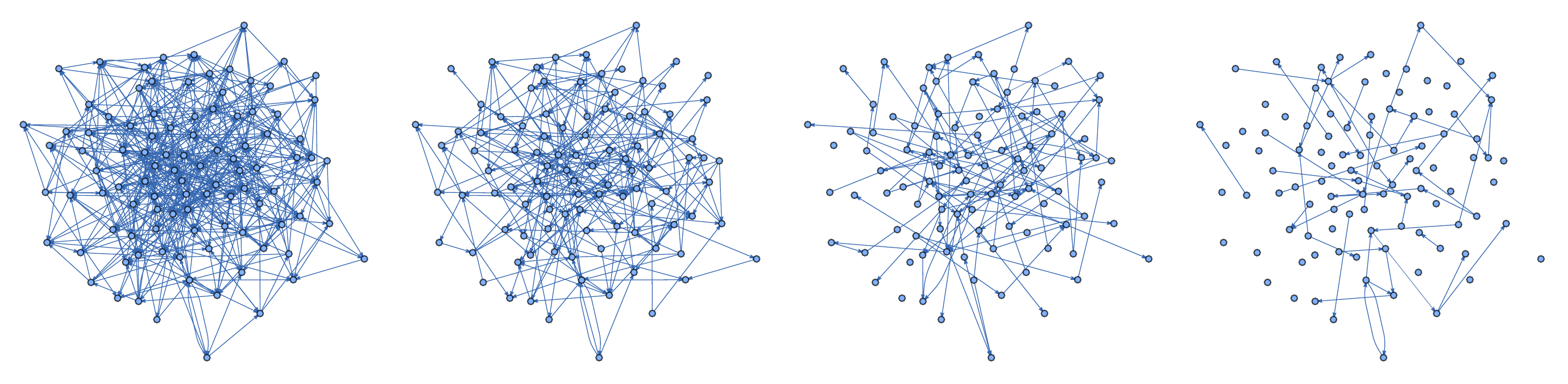}
    \put(8,-1){$G=G_{0.0}$}
    \put(36,-1){$G_{0.5}$}
    \put(61,-1){$G_{0.75}$}
    \put(87,-1){$G_{0.9}$}
    \end{overpic}
    \end{tabular}
\caption{A random digraph (directed Erd\H{o}s--R\'enyi graph) $G=G_{0.0}$ sampled from the $G(100,0.05)$ model is shown together with the thinned graphs $G_{0.5}$, $G_{0.75}$, and $G_{0.9}$ obtained by independently removing fractions $0.5$, $0.75$, and $0.9$ of the edges, respectively. The graphs are displayed from left to right in the order $G_{0.0}$, $G_{0.5}$, $G_{0.75}$, and $G_{0.9}$. \textcolor{black}{In our numerical experiments a directed 2-cycle is added to each graph, ensuring it has a positive spectral radius. (This cycle can be seen, for instance, in $G_{0.9}$).}}\label{fig:8}
\end{figure*} 

\begin{proof}
Let $t\geq t_0$ and suppose that
$\mathbf{r}(t)\in\Omega_\varepsilon^+$.
\textcolor{black}{Then $1-\varepsilon\leq r_j(t)\leq 1$ for all $j$.
Since $A_{ij}\geq 0$, we have
\[
(\mathbf{A}\mathbf{r}(t))_i
=\sum_{j=1}^n A_{ij}r_j(t)
\geq (1-\varepsilon)\sum_{j=1}^n A_{ij}
\geq s_{\min}(\mathbf{A})(1-\varepsilon).
\]
Using the lower bound on the input,
\begin{align*}
\big(\rho \mathbf{A}\mathbf{r}(t)
+\sigma W_{\mathrm{in}}\mathbf{u}(t)\big)_i
&\geq \rho s_{\min}(\mathbf{A})(1-\varepsilon)-\sigma M\geq K.
\end{align*}}
Since $\tanh$ is monotonically increasing,
\[
\tanh\big(
\rho(\mathbf{A}\mathbf{r}(t))_i
+\sigma(W_{\mathrm{in}}\mathbf{u}(t))_i
\big)
\geq \tanh(K).
\]
Moreover,
\[
\tanh(K)
=1-\frac{2e^{-2K}}{1+e^{-2K}}
\geq 1-2e^{-2K}
\geq 1-\varepsilon.
\]
\textcolor{black}{
On any lower boundary face where $r_i(t)=1-\varepsilon$,
\begin{align*}
\dot r_i(t)
&=\gamma\left[
-(1-\varepsilon)
+\tanh\big(
\rho(\mathbf{A}\mathbf{r}(t))_i
+\sigma(W_{\mathrm{in}}\mathbf{u}(t))_i
\big)\right]\\
&\geq 0.
\end{align*}
On any upper boundary face where $r_i(t)=1$,
\begin{align*}
\dot r_i(t)
&=\gamma\left[
-1+\tanh\big(
\rho(\mathbf{A}\mathbf{r}(t))_i
+\sigma(W_{\mathrm{in}}\mathbf{u}(t))_i
\big)\right]\leq 0,
\end{align*}
since $\tanh(x)\leq 1$ for all $x$.
Thus, the vector field points inward or is tangent
on every boundary face of $\Omega_\varepsilon^+$.
By the standard invariance criterion for closed
rectangular sets, $\Omega_\varepsilon^+$ is forward invariant.}
\end{proof}

Theorem~\ref{thm:3} shows that saturation of the responses near $\mathbf{r}(t)=1$ is governed not only by the spectral parameter $\rho$, but by its interaction with the topology of the reservoir network. The relevant quantity here is
\[
\mathcal{C} := \rho s_{min}(\mathbf{A}),
\]
from Equation \eqref{eq:comb}, which combines the interaction strength $\rho$ with the minimum connectivity $s_{min}$, \textcolor{black}{the network's minimum row sum}. We refer to $\mathcal C$ as the \emph{effective connectivity}. Notably, this quantity arises directly from the proof of Theorem \ref{thm:3} through a bound on the strength of the inputs at each node.

The appearance of $\mathcal{C}$ reflects two complementary mechanisms: $\rho$ controls the interaction strength within the reservoir network, \textcolor{black}{while
$s_{\min}(\mathbf{A})$ measures the weakest node's total incoming connectivity. For a binary adjacency matrix, $s_{\min}(\mathbf{A})$ is the minimum in-degree; for a nonnegative weighted matrix, it is the minimum weighted in-degree.} Either parameter's effect alone is insufficient to ensure saturation; strong interaction strength can be limited by sparse connectivity, and well-connected networks may remain non-saturating with weak interactions. Saturation emerges only when both effects combine.

This saturation is illustrated in Figure~\ref{fig:consistency_vpt} for the negative regime $\Omega_\epsilon^-=\{\mathbf r\in\mathbb R^n:
r_i\le -1+\varepsilon\text{ for all } i=1,\ldots,n\}$, shown via the dashed line, where large values of $\rho$ lead to highly compressed reservoir responses. (An analogous argument implies $\Omega_\epsilon^-$ is forward invariant under similar conditions.)

\textcolor{black}{
As $\mathcal C$ increases, Theorem~\ref{thm:3} guarantees that increasingly small neighborhoods of the saturated states are forward invariant. Although this does not guarantee that all trajectories enter these regions, trajectories initialized within them remain saturated and
exhibit the diversity collapse described in the following.}
 
\begin{corollary}\textbf{(Diversity Collapse)}\label{cor:collapse}
Assume the hypotheses of Theorem~\ref{thm:3}, and suppose that
\(\textcolor{black}{\mathbf r_{\epsilon}(t_0)}\in\Omega_\varepsilon^+\) \textcolor{black}{where $\mathbf{r}_{\epsilon}(t_0)$ is a family of trajectories that depends on $\epsilon$}. Then, over the interval $[t_0,T]$,
\[
D(\textcolor{black}{\mathbf r_\epsilon}, [t_0,T])\le C\varepsilon,
\]
where \(D\) denotes any of the diversity measures
\(D_s\), \(D_r\), \(D_\sigma\), or \(D_c\), and the constant
\(C>0\) depends only on the chosen diversity measure. In particular, over the interval $[0,T]$,
\begin{equation}\label{eq:asymdiv}
\lim_{\varepsilon\to0}
\limsup_{T\to\infty}
D(\textcolor{black}{\mathbf r_\varepsilon};[0,T])=0.
\end{equation}
for each diversity measure.
\end{corollary}

A proof of Corollary \ref{cor:collapse} is found in Appendix \ref{app:diversity-collapse-proof}. We note that the quantity on the left-hand side of Equation \eqref{eq:asymdiv} resembles the topological entropy of a dynamical system. This similarity is not coincidental, as both topological entropy and diversity are measures of complexity. However, while topological entropy measures the asymptotic growth rate of distinguishable trajectories, Corollary \ref{cor:collapse} shows that the diversity of reservoir responses vanish as the effective connectivity grows without bound.

\textcolor{black}{Since $\rho s_{\min}(\mathbf{A})\leq \rho \|\mathbf{A}\mathbf{1}\|_2/\|\mathbf{1}\|_2 \leq \rho\|\mathbf{A}\|_2$, it then follows that $\mathcal{C}\leq\mathcal{G}$. For a fixed $\mathbf{A}\neq 0$, both quantities scale linearly with $\rho$, and
their ratio is
\[
\frac{\mathcal{C}}{\mathcal{G}}
=\frac{s_{\min}(\mathbf{A})}{\|\mathbf{A}\|_2}.
\]
Thus, varying $\rho$ changes their magnitudes together, while changes to
the network structure can alter their relative size. In the following section we vary both to investigate how the proxies described in Section \ref{sec:prox} and VPT are effected.}

\section{Thinned Reservoirs}\label{nets}
In this section we \textcolor{black}{simultaneously vary both $\mathcal{G}=\rho\|\mathbf{A}\|_2$ and} $\mathcal{C}=\rho s_{min}(\mathbf{A})$. This is done by varying the reservoir's spectral radius and network connectivity by removing reservoir edges, i.e. thinning the reservoir. This allows us to compare consistency and the proposed diversity measures as proxies for forecasting accuracy.

Network thinning is broadly related to sparsification and pruning methods in machine learning, which seek smaller subnetworks that retain the computational capability of a larger architecture. Similar ideas have appeared in reservoir computing, where sparse and even very-low-connectivity reservoirs can preserve strong memory, and forecasting performance \cite{Yadav2025Pruning,Griffith2019}. Our approach differs from conventional pruning and lottery-ticket methods because the weights are not trained and then removed according to their importance. Instead, connections are randomly removed before evaluation in order to control the reservoir's effective connectivity and thereby alter its response dynamics. Although this operation also resembles dropout or DropConnect at the level of randomly masking network components, the thinning here is fixed rather than resampled during training. 

\subsection{Thinned Processing Networks}\label{sub:thinnednets}
As described in the previous section, \(\mathcal{C}\) captures the joint influence of interaction strength and \textcolor{black}{minimal} network connectivity, which plays a central role in governing the onset of saturation and diversity collapse (cf. Theorem~\ref{thm:3}). As described above, we vary \(\mathcal{C}\) by jointly changing \(\rho\) and the minimal in-degree \(s_{min}\), the latter via thinning of the reservoir's adjacency matrix.

We assume the network's adjacency matrix is drawn from a directed Erdős--Rényi graph $G(n,p)$, a commonly used model for constructing random reservoirs \cite{lu2018attractor,Griffith2019,Koster2022} (cf. Examples \ref{ex:1} and \ref{ex:2}). Thinning is performed by independently removing each directed edge with probability \(p_{\mathrm{thin}} \in [0,1]\), yielding a sparser graph. In this setting, thinning maps \(G(n,p)\) to \(G(n,\tilde p)\) with \(\tilde p = p(1-p_{\mathrm{thin}})\), so that the graph's average degree and therefore its average minimum degree is a \textcolor{black}{nonincreasing} function of $p_{thin}$.

\begin{figure*}
    \begin{tabular}{cc}
    \begin{overpic}[scale=.23]{figures_tmp_1/response_signal.png}
    \end{overpic} &
    \begin{overpic}[scale=.23]
    {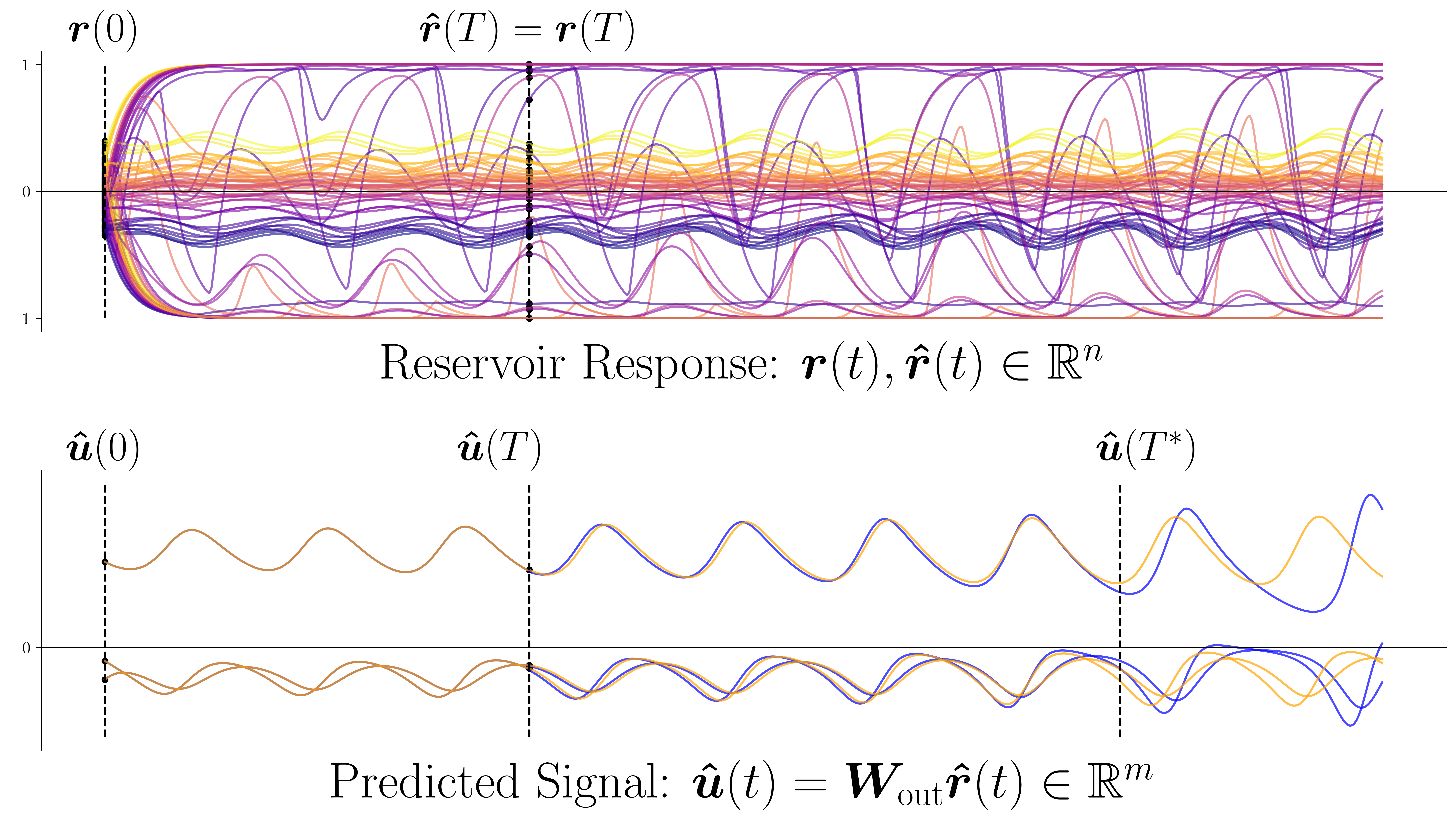}
    \end{overpic}
    \end{tabular}
\caption{Top Left: The responses $\mathbf{r}(t)\in\mathbb{R}^n$ of the reservoir in Figure \ref{fig:4} (top right) are shown in which $\rho=25$. Bottom Left: The predicted response of the reservoir $\hat{\mathbf{u}}(t)\in\mathbb{R}^3$ is shown in yellow with the blue curves representing the true solution $\mathbf{u}(t)\in\mathbb{R}^3$. Top Right: The more diverse responses $\mathbf{r}(t)\in\mathbb{R}^n$ of the thinned version of this reservoir again with $\rho=25$ but with $p_{thin}=0.8$, which removes eighty percent of the reservoir's edges. Bottom Right: The predicted response of this reservoir $\hat{\mathbf{u}}(t)\in\mathbb{R}^3$ is shown as in the bottom left. The VPT of the first reservoir is $t_*=0.0$. The second is $t_*=2.77$.}\label{fig:9}
\end{figure*} 

To vary the reservoir's spectral \textcolor{black}{scaling (radius)} independently of the graph structure, we normalize the thinned adjacency matrix to have unit spectral radius. \textcolor{black}{However, the graph may be acyclic, in which case its adjacency matrix has zero spectral radius and cannot be normalized. As such we add a directed $2$-cycle to each graph we create. Let $\mathbf{B}\in\{0,1\}^{n\times n}$ denote the resulting adjacency matrix after the cycle is added. Then $\text{rad}(\mathbf{B})>0$, and we define the reservoir's adjacency matrix to be $\mathbf{A}=\mathbf{B}/\text{rad}(\mathbf{B})$, so that $\text{rad}(\mathbf{A})=1$ and $s_{min}(\mathbf{A})=s_{min}(\mathbf{B})/\text{rad}(\mathbf{B})$. The reservoir's internal matrix is then scaled by the spectral scaling parameter giving it spectral radius $\rho$.} 

Figure~\ref{fig:8} shows a graph $G$ sampled from $G(100,0.05)$ together with the thinned graphs $G_{0.5}$, $G_{0.75}$, and $G_{0.9}$ corresponding to thinning parameters $p_{\mathrm{thin}}=0.5$, $0.75$, and $0.9$, respectively \textcolor{black}{with a two cycle added to each.} This procedure enables a systematic study of how changes in effective connectivity influence consistency, diversity, and the accuracy of reservoir computing systems.

In the following example, we illustrate how thinning affects the predictive accuracy of the reservoir described in Example~\ref{ex:1}. In particular, reducing connectivity via thinning can improve performance in poorly functioning reservoirs by reducing $\mathcal{C}=\rho s_{min}$, promoting greater response diversity.

\begin{example}\textbf{(Thinned Reservoir)}\label{ex:2} Consider the reservoir in Example \ref{ex:1} in which $\rho=25$ with responses and predictions shown in Figure \ref{fig:4} (right panels) and again in Figure \ref{fig:9} (left panels). We modify this reservoir by thinning its underlying network using $p_{thin}=0.8$, removing $80\%$ of its edges. 

The resulting thinned reservoir has the response vector $\mathbf{r}(t)$, shown in Figure \ref{fig:9} (top right), which recovers much of the original reservoir's response diversity (cf. Figure \ref{fig:4} (top left)). In fact, the new thinned reservoir with $(\rho,p_{thin})=(25,0.8)$ achieves a slightly higher VPT of $t_*=2.77$ (see Figure \ref{fig:9} (bottom right)) compared to the original unthinned reservoir where $(\rho,p_{thin})=(\textcolor{black}{1.5},0)$.   
\end{example}

In Example~\ref{ex:1}, we begin with a well-performing reservoir and degrade its accuracy by increasing its spectral radius, thereby increasing its effective connectivity. In Example~\ref{ex:2}, we begin with the resulting low-VPT reservoir and observe that reducing its connectivity via thinning allows us to more than recover its original predictive performance.

In the following section, we investigate more systematically whether decreasing a network's effective connectivity can improve short-term forecasting on the Lorenz, \textcolor{black}{R\"ossler, and Thomas attractors}.

\setlength{\fboxsep}{3pt}
\setlength{\fboxrule}{0.6pt}

\begin{figure*}
\centering

\fbox{
\begin{minipage}{0.30\textwidth}
\centering
\includegraphics[width=\linewidth,
    height=1.62in]{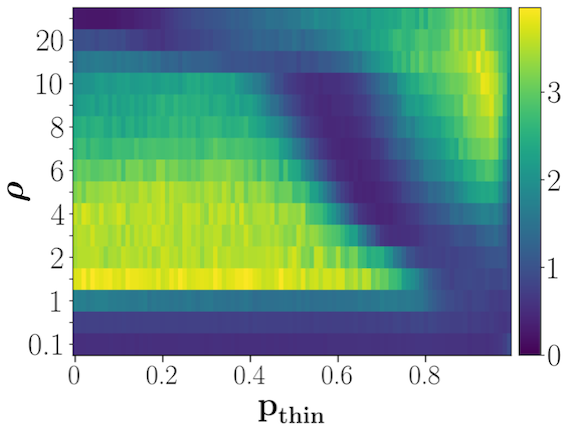}
\subcaption{Valid Prediction Time: VPT}

\vspace{1em}

\includegraphics[width=\linewidth,
    height=1.58in]{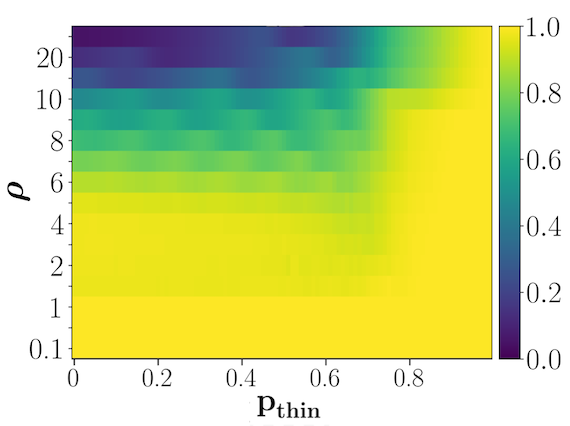}
\subcaption{Consistency: $\Gamma(\mathbf{r})$}
\end{minipage}
}
\hfill
\fbox{
\begin{minipage}{0.30\textwidth}
\centering
\includegraphics[width=\linewidth,
    height=1.6in]{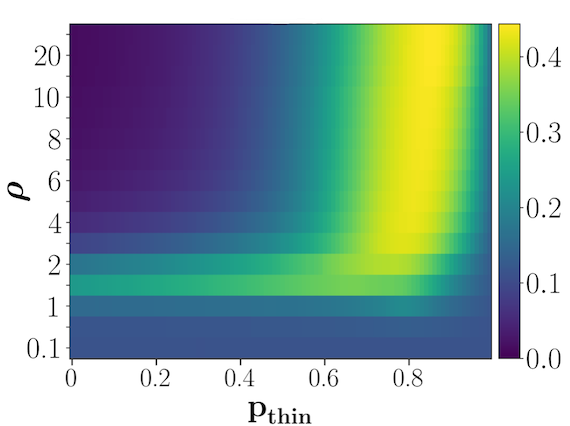}
\subcaption{Spatial Diversity: $D_s(\mathbf{r})$}

\vspace{1em}

\includegraphics[width=\linewidth,
    height=1.6in]{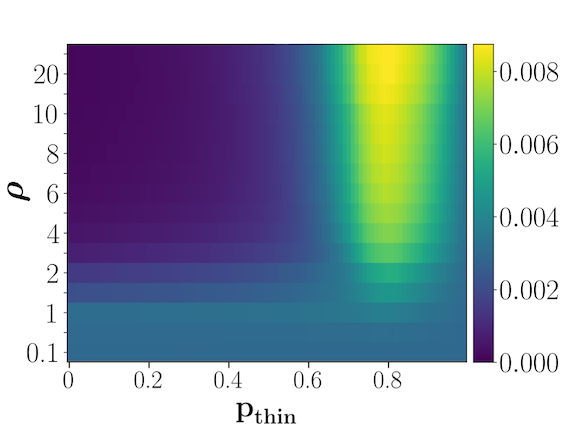}
\subcaption{Rate Diversity: $D_r(\mathbf{r})$}
\end{minipage}
}
\hfill
\fbox{
\begin{minipage}{0.30\textwidth}
\centering
\includegraphics[width=\linewidth,
    height=1.61in]{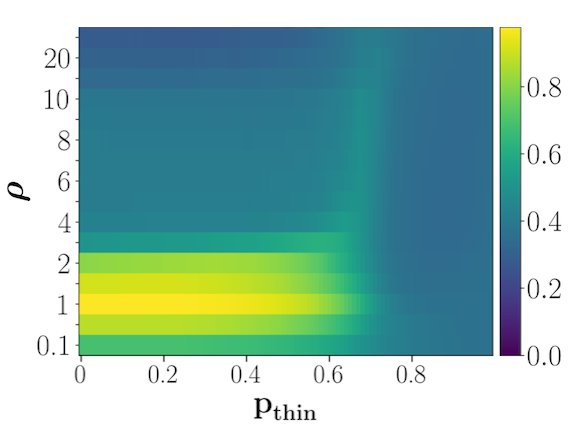}
\subcaption{Spectral Diversity: $D_\sigma(\mathbf{r})$}

\vspace{1em}

\includegraphics[width=\linewidth,
    height=1.59in]{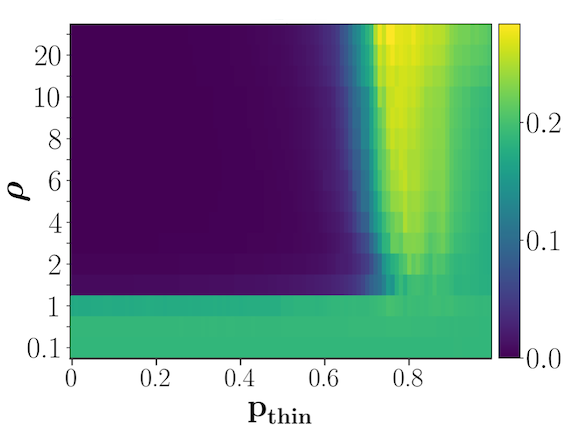}
\subcaption{Rank Diversity: $D_c(\mathbf{r})$}
\end{minipage}
}
\caption{Lorenz System: Dependence of reservoir performance and diversity measures on spectral radius \(\rho\) and connectivity thinning \(p_{\mathrm{thin}}\). Panels show two-dimensional sweeps over \(\rho \in [0,25]\) and \(p_{\mathrm{thin}} \in [0,1]\). The first column shows the standard reservoir measures of (a) valid prediction time and (b) consistency. The VPT panel contains two regions of high performance: the \textit{classical regime} in the lower-left corner and the \textit{thinned regime} in the upper-right corner. The second column shows trajectory-based diversity measures of (c) spatial and (d) rate diversity. The third column shows response-matrix diversity measures of (e) spectral and (f) rank diversity. Color indicates magnitude, from low (purple) to high (yellow). To better visualize (e) a sigmoid function has been applied to the z-score of the original diversity measure.\label{fig:11}}
\end{figure*}

\subsection{Numerical Results: Diversity, Consistency, and Accuracy}\label{sec:thinned}

The goal of this section is to compare the effectiveness of consistency and diversity as proxies for forecasting performance in reservoir computers. The previous section showed that when the effective connectivity $\mathcal{C}=\rho s_{min}$ becomes sufficiently large, reservoir dynamics undergo a collapse in diversity that is associated with degraded forecasting performance, even when consistency remains high (cf. Theorem \ref{thm:3}). Motivated by this observation, we systematically vary both the spectral radius $\rho$ and the minimal degree $s_{min}$ of the reservoir network---the latter through the thinning parameter $p_{\mathrm{thin}}$---to investigate how these quantities affect consistency, the diversity measures introduced earlier, and valid prediction time (VPT) on the Lorenz attractor.

For all experiments, we fix the reservoir and training parameters similar to the reservoirs in \cite{lu2018attractor} setting $n=500$, $p=0.01$, $\gamma=10$, $\sigma=0.014$, $\alpha=2\times10^{-8}$, $\textcolor{black}{T=40}$, and use the prediction tolerance $\epsilon=5$. \textcolor{black}{The matrix $\mathbf{W}_{in}$ is chosen to have entries $[\mathbf{W}_{in}]_{ij}\sim U(-1,1)$.} We systematically vary the thinning parameter and spectral radius over the ranges
\begin{align}\label{eq:param1}
p_{\mathrm{thin}}\in\{0,0.01,0.02,&\dots0.98,0.99,1\}\\
\rho\in\{0.1,0.5,1,1.5,2,3,4&,\dots,10,15,20,25\}.\label{eq:param2}
\end{align}
For each parameter pair $(p_{\mathrm{thin}},\rho)$, we perform $400$ independent trials.

Each trial begins by fixing the corresponding network topology and reservoir parameters, after which an input signal $\mathbf{u}(t)$ is generated from the Lorenz system. To do this, we first choose a random initial condition near the Lorenz attractor and evolve the trajectory forward over the interval $t\in[-40,0]$ to remove transient dynamics and obtain a point sufficiently close to the attractor. Using this point as the initial condition, we generate the input time series $\mathbf{u}(t)$ on the interval $t\in[0,40]$ using \textit{lsoda} from the FORTRAN library \textit{odepack} via the Python wrapper \textit{scipy}.

To compute the matrix $\mathbf{W}_{\mathrm{out}}$ in Equation~\eqref{eq:2}, we use the discrete timestep $\tau=0.01$ with $L=4\times10^3$. \textcolor{black}{Forecasts are evaluated over $t\in[40,50]$. If the prediction error does not exceed the tolerance $\epsilon=5$ during this interval, the recorded VPT is $10$. For the consistency calculation, responses with standard deviation at most \(10^{-9}\) are mean-centered but not rescaled, avoiding division by a near-zero value.} The Python libraries, code, and datasets supporting these experiments are available in \cite{Passey_ChaosReservoir, Passey_Rescomp, seyfdall_thinned_rescomp}.

Figure~\ref{fig:11}(a) reveals that predictive performance is concentrated in two disconnected regions of the \((\rho,p_{\mathrm{thin}})\) parameter space. The first lies in the lower-left corner and corresponds to what we call the \emph{classical regime} where $(\rho,p_{thin})\approx(1.5,0)$, characterized by relatively small spectral radius and limited thinning. This is the region commonly considered in reservoir computing \cite{lymburn2019reservoir,whiteaker2022reducing,jiang2019modelfree} . 

More surprising is the second region of high VPT located in the upper-right corner of the parameter space. We refer to this as the \emph{thinned regime}. Here, reservoirs achieve predictive performance comparable to that of the classical regime despite possessing both large spectral radius and highly sparse connectivity where $(\rho,p_{thin})\approx(10,0.95)$. The existence of this region suggests that poor performance at large \(\rho\) is not a consequence of spectral scaling alone. Rather, a large amount of thinning can compensate for high spectral radius by reducing network connectivity and, consequently, the effective connectivity \(\mathcal C=\rho s_{min}\).

\setlength{\fboxsep}{3pt}
\setlength{\fboxrule}{0.6pt}

\begin{figure*}
\centering

\fbox{
\begin{minipage}{0.30\textwidth}
\centering
\includegraphics[width=\linewidth,
    height=1.6in]{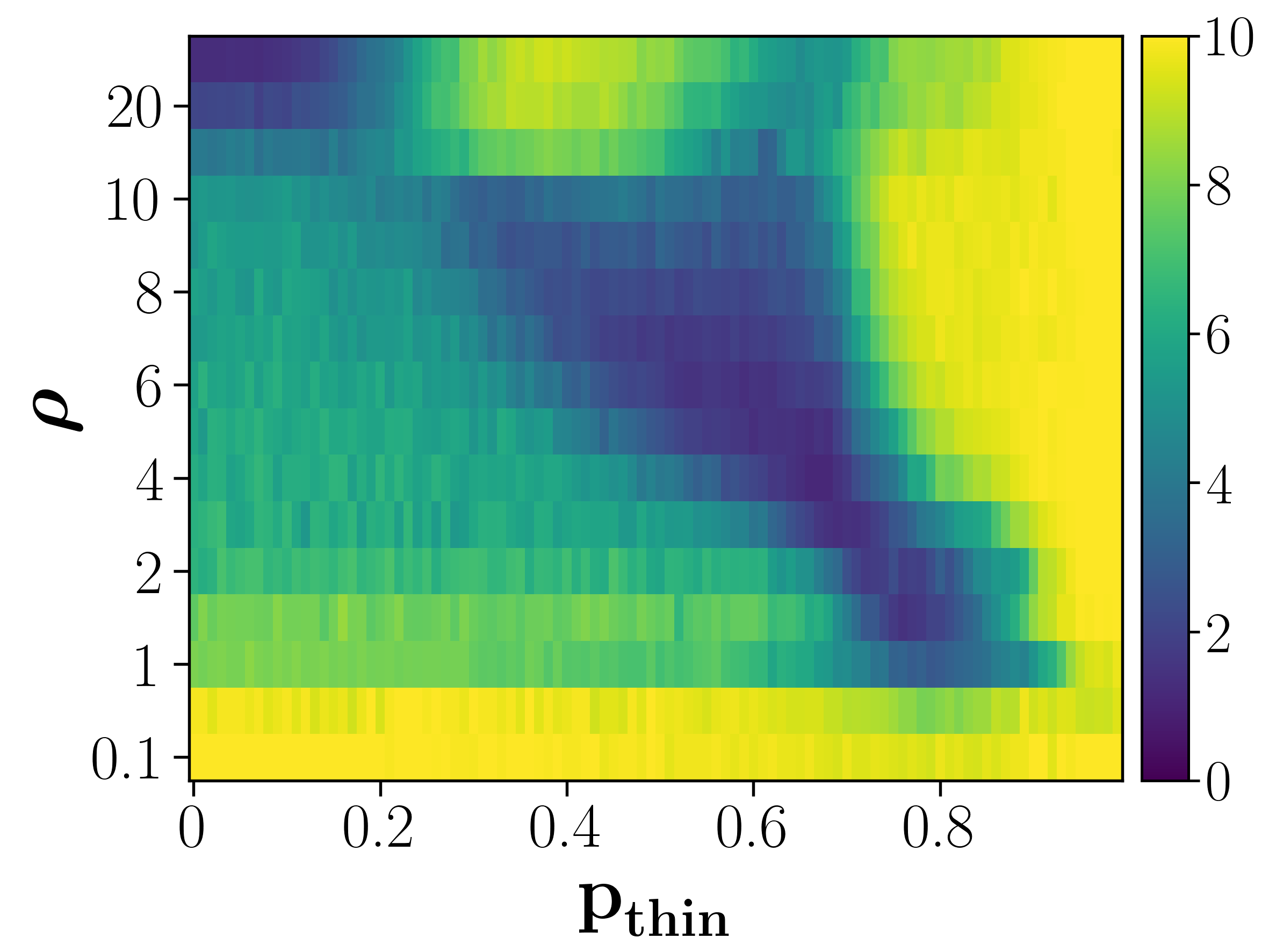}
\subcaption{Valid Prediction Time: VPT}

\vspace{1em}

\includegraphics[width=\linewidth,
    height=1.6in]{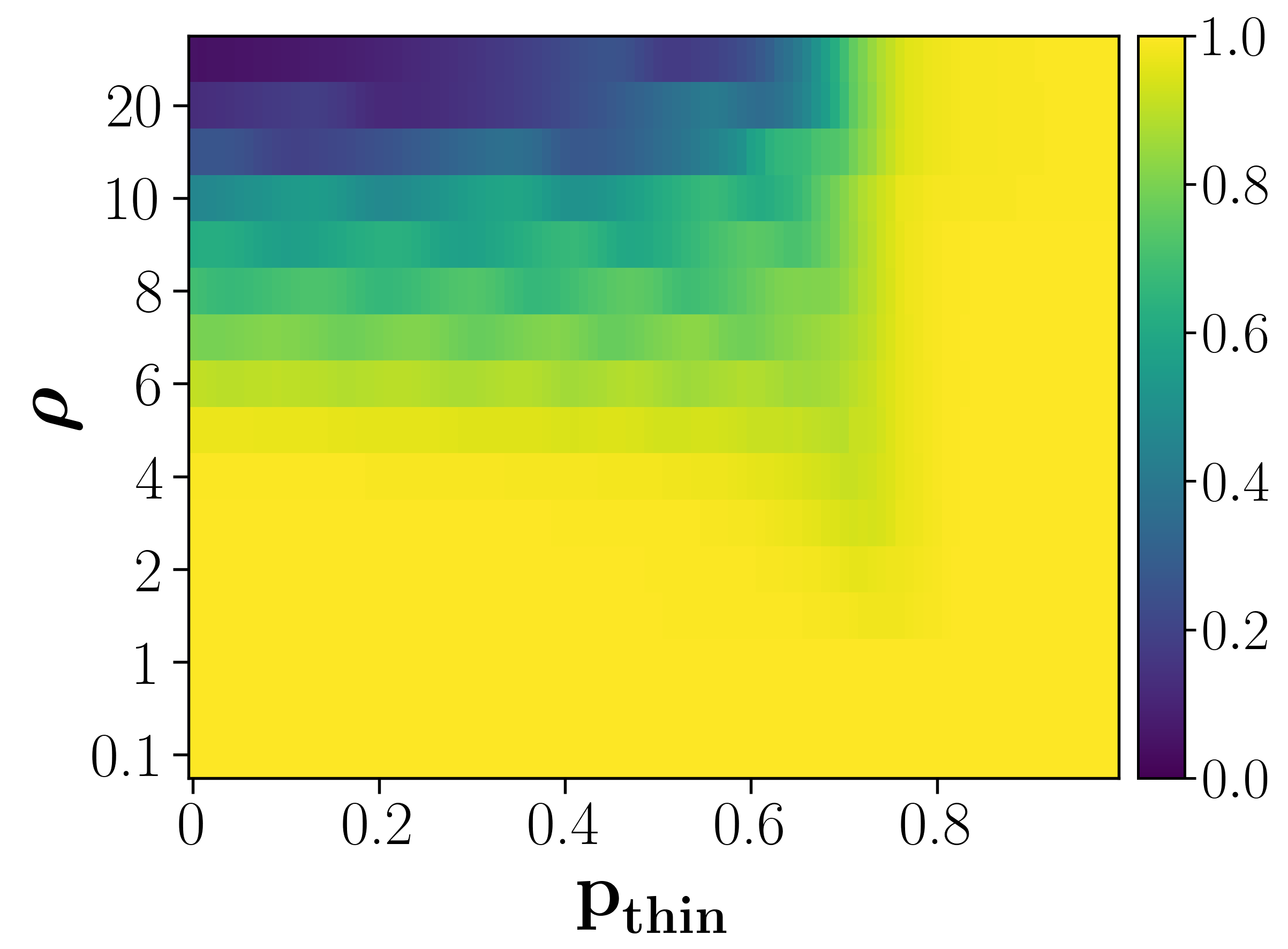}
\subcaption{Consistency: $\Gamma(\mathbf{r})$}
\end{minipage}
}
\hfill
\fbox{
\begin{minipage}{0.30\textwidth}
\centering
\includegraphics[width=\linewidth,
    height=1.6in]{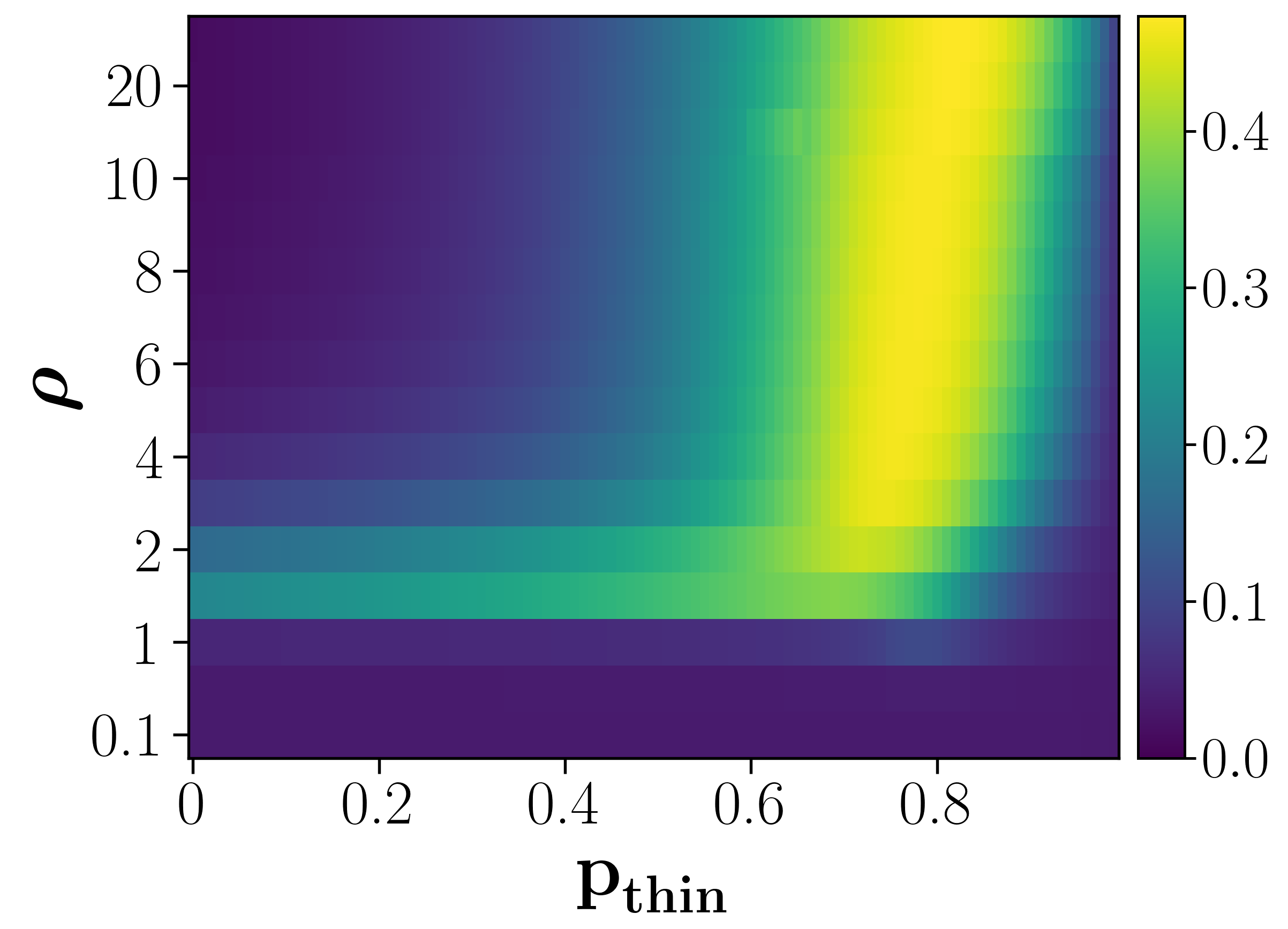}
\subcaption{Spatial Diversity: $D_s(\mathbf{r})$}

\vspace{1em}

\includegraphics[width=\linewidth,
    height=1.6in]{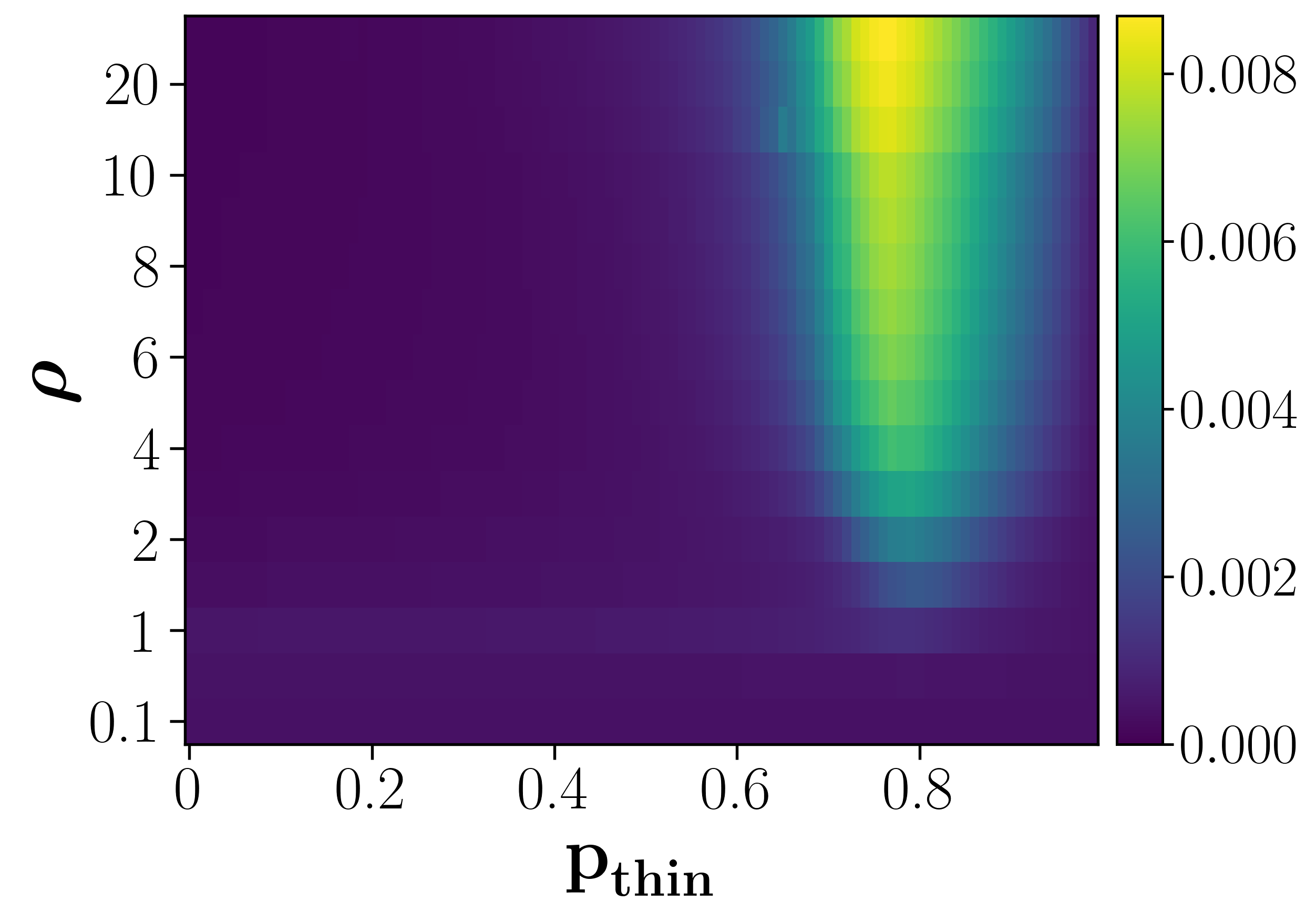}
\subcaption{Rate Diversity: $D_r(\mathbf{r})$}
\end{minipage}
}
\hfill
\fbox{
\begin{minipage}{0.30\textwidth}
\centering
\includegraphics[width=\linewidth,
    height=1.57in]{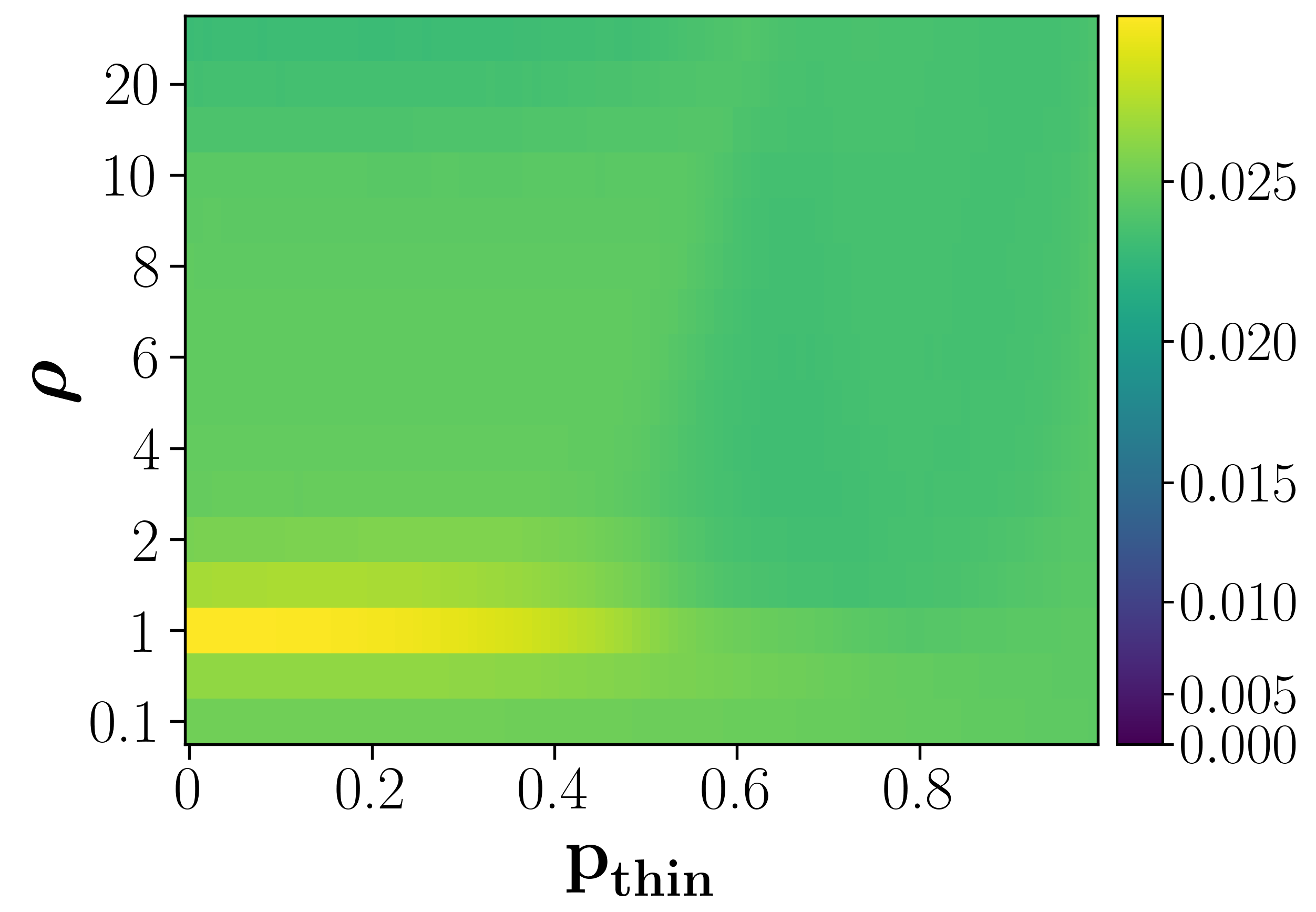}
\subcaption{Spectral Diversity: $D_\sigma(\mathbf{r})$}

\vspace{1em}

\includegraphics[width=\linewidth,
    height=1.61in]{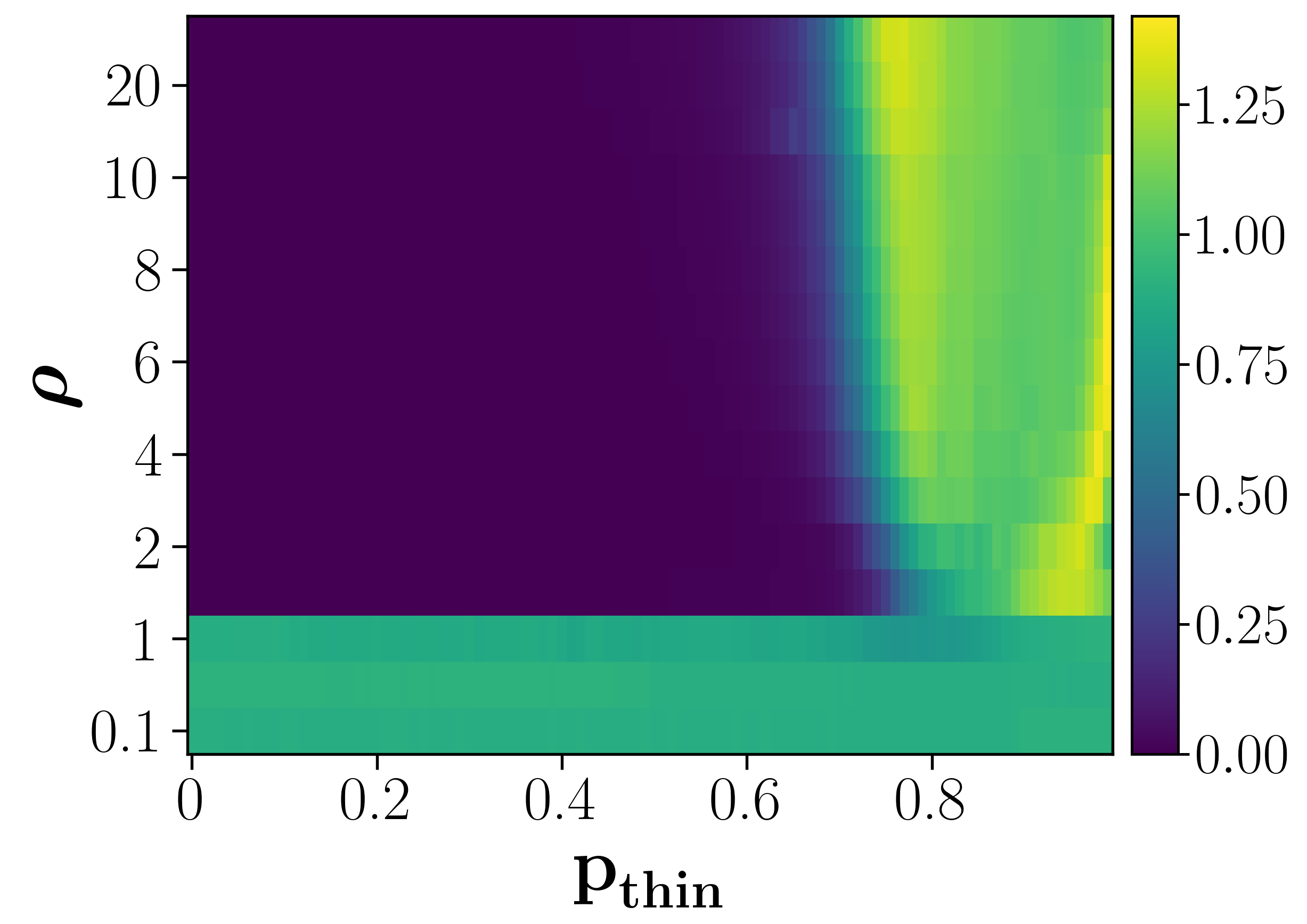}
\subcaption{Rank Diversity: $D_c(\mathbf{r})$}
\end{minipage}
}
\caption{\textcolor{black}{Reservoir performance for the R\"ossler system across the same $(p_{thin},\rho)$ sweep as in Figure~\ref{fig:11.0}. As in the Lorenz case, high VPT occurs in both the classical regime (weaker thinning, lower $\rho$) and the thinned regime (stronger thinning, higher $\rho$). It also appears in a new intermediate region (high $\rho$, medium thinning).\label{fig:11.0}}}
\end{figure*}

\begin{figure}
    \centering
    \begin{overpic}[scale=.4]{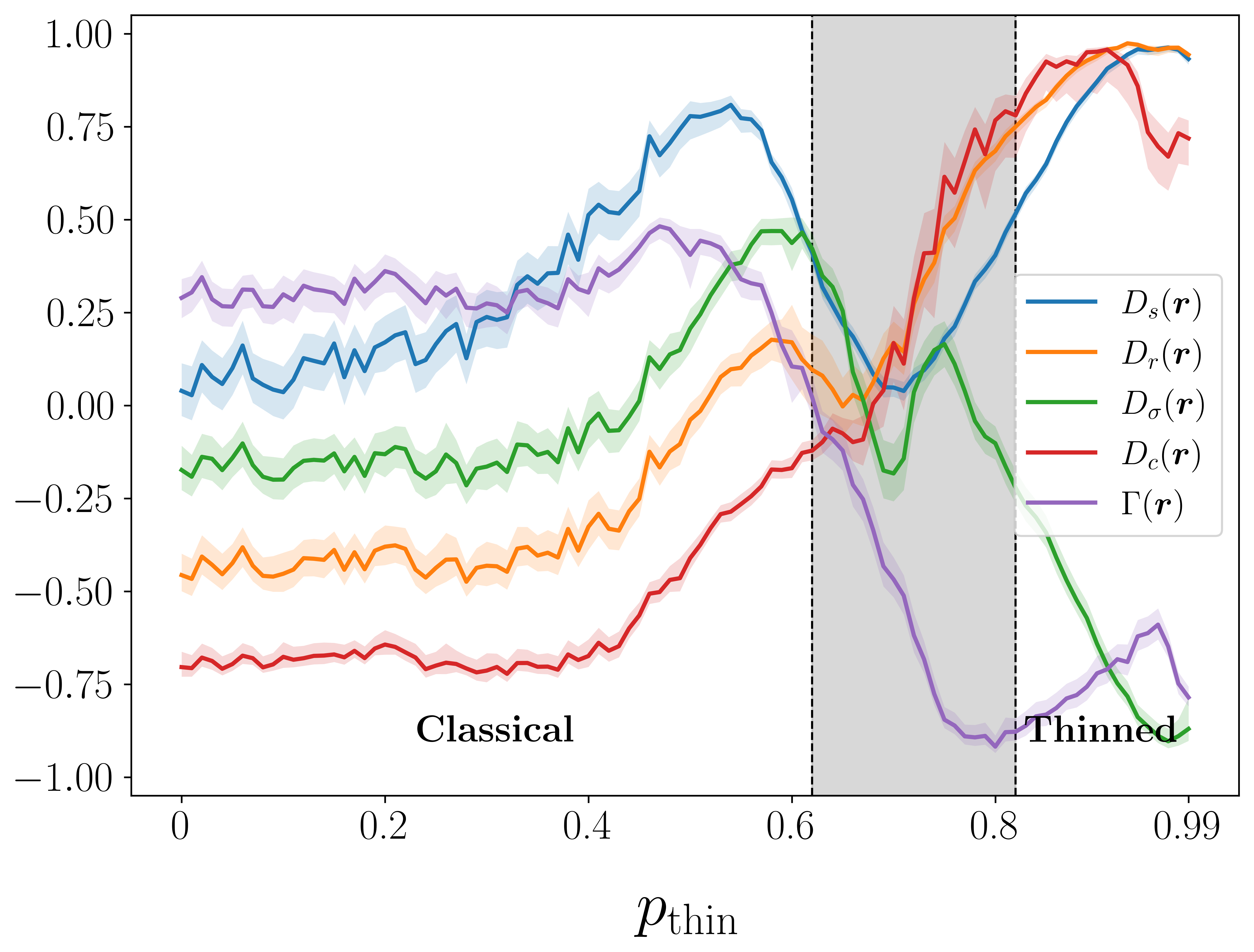}
    % \put(29,15){Classical}
    % \put(83,15){Thinned}
    \end{overpic} 
    \caption{\textcolor{black}{Correlation between VPT and candidate proxy measures across levels of network thinning for the Lorenz system are shown. At each fixed $p_{\mathrm{thin}}$, the Pearson correlation between mean VPT and each mean proxy measure is then computed across the 16 spectral radii $\rho \in [0,25]$. Error bars indicate the variability in the correlations across reservoir realizations, estimated using bootstrap resampling. Consistency is shown in purple, spatial diversity in blue, spectral diversity in green, rate diversity in orange, and rank diversity in red. The classical regime (left) and thinned regime (right) are separated by the grey transition region.}}
    \label{fig:scores_correlation_all_p_thin}
\end{figure}  

Consistency is high throughout both the classical and thinned regimes, reinforcing its role as an important prerequisite for accurate prediction. At the same time, consistency remains high across substantial portions of the parameter space where VPT is poor, indicating that consistency is unable, by itself, to discriminate between accurate and inaccurate reservoirs.

\setlength{\fboxsep}{3pt}
\setlength{\fboxrule}{0.6pt}

\begin{figure*}
\centering

\fbox{
\begin{minipage}{0.30\textwidth}
\centering
\includegraphics[width=\linewidth,
    height=1.6in]{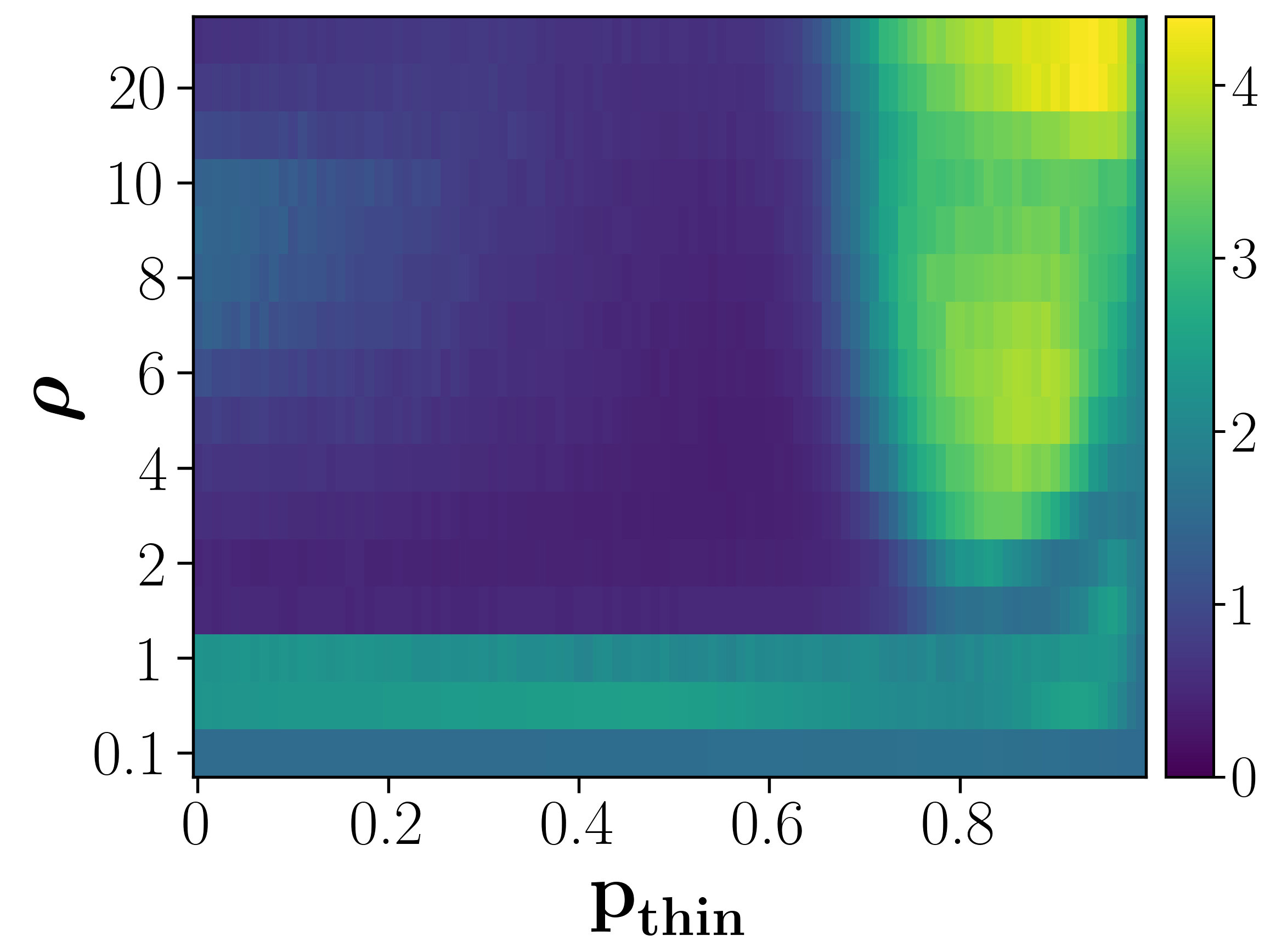}
\subcaption{Valid Prediction Time: VPT}

\vspace{1em}

\includegraphics[width=\linewidth,
    height=1.6in]{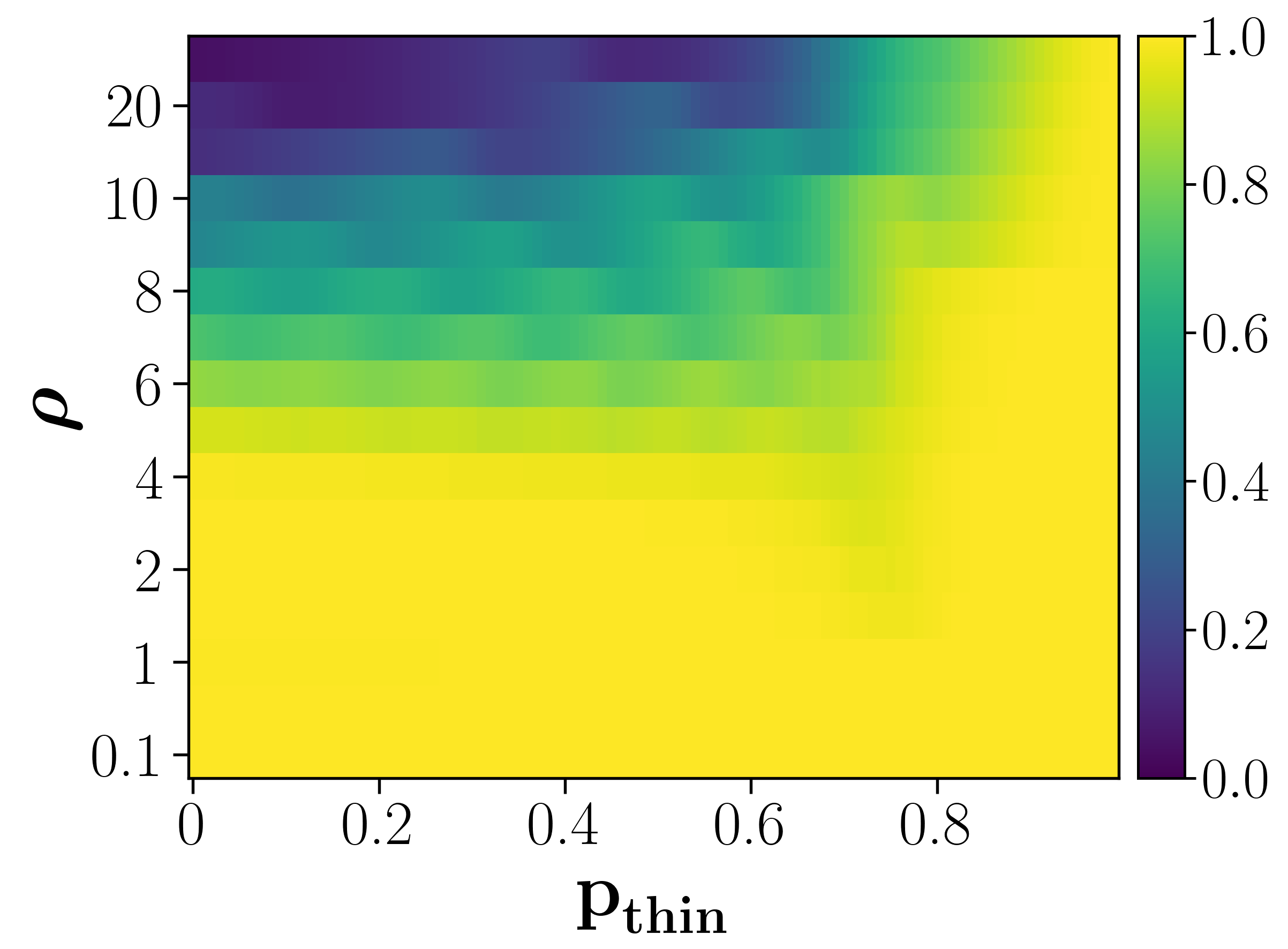}
\subcaption{Consistency: $\Gamma(\mathbf{r})$}
\end{minipage}
}
\hfill
\fbox{
\begin{minipage}{0.30\textwidth}
\centering
\includegraphics[width=\linewidth,
    height=1.6in]{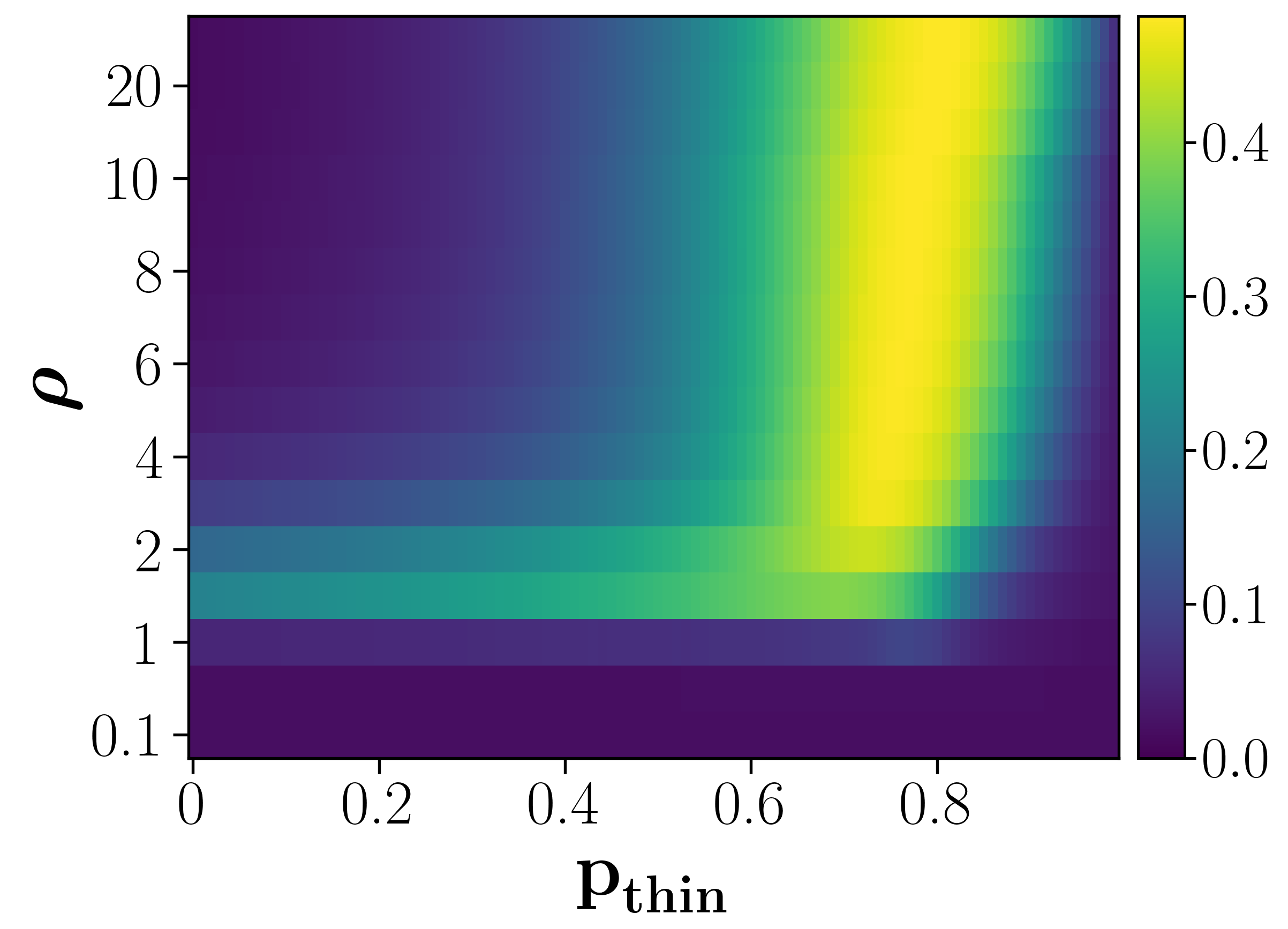}
\subcaption{Spatial Diversity: $D_s(\mathbf{r})$}

\vspace{1em}

\includegraphics[width=\linewidth,
    height=1.6in]{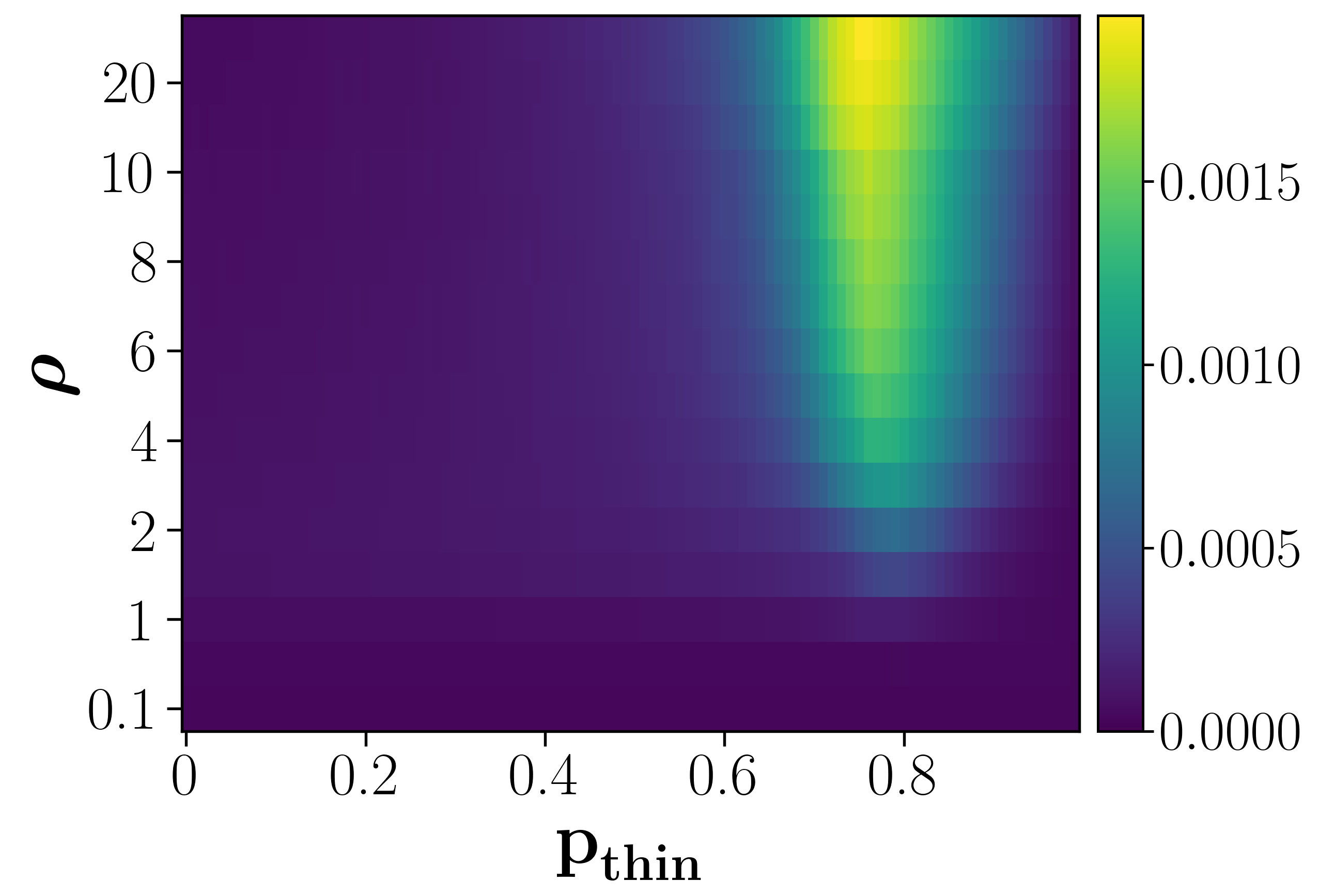}
\subcaption{Rate Diversity: $D_r(\mathbf{r})$}
\end{minipage}
}
\hfill
\fbox{
\begin{minipage}{0.30\textwidth}
\centering
\includegraphics[width=\linewidth,
    height=1.57in]{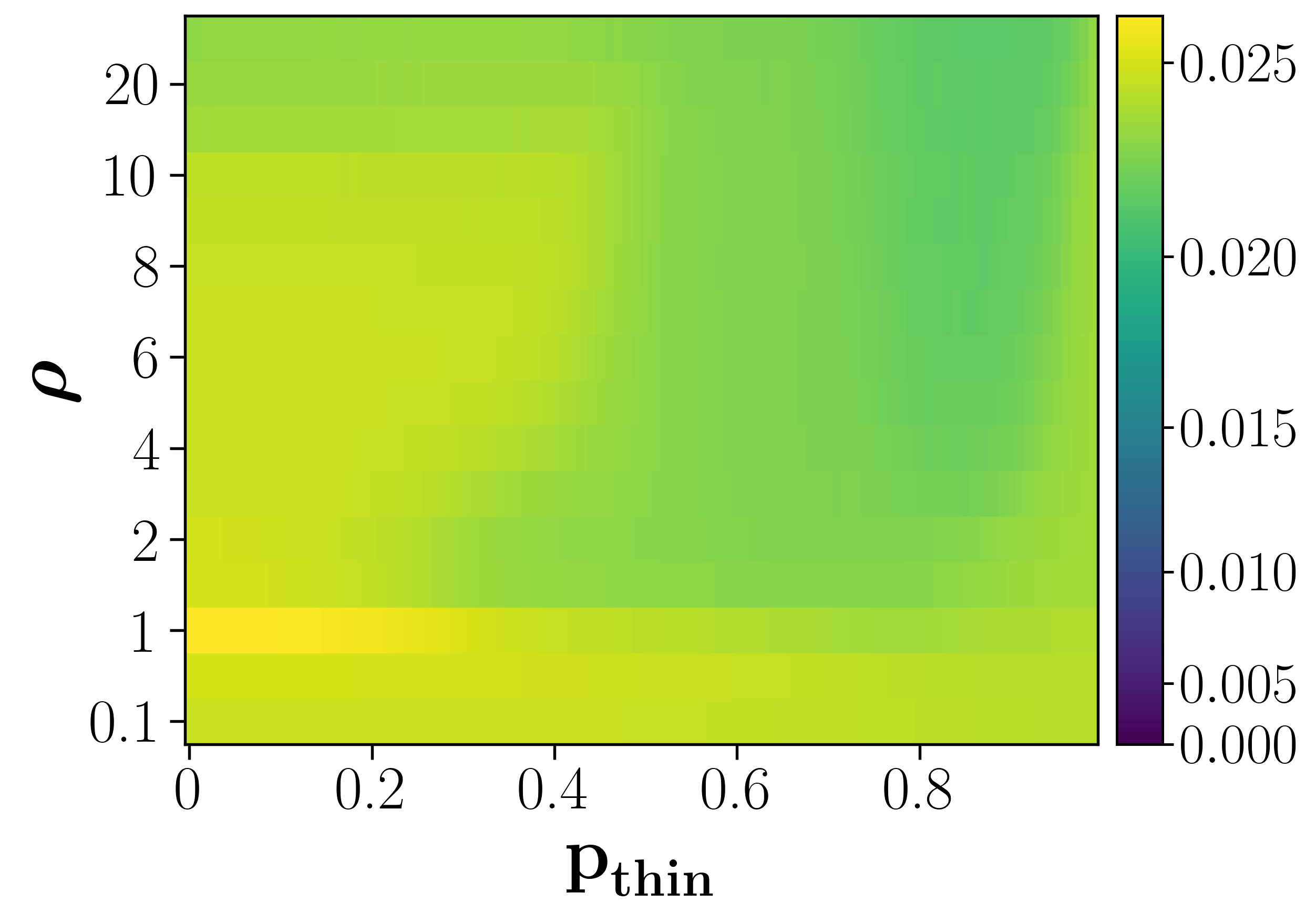}
\subcaption{Spectral Diversity: $D_\sigma(\mathbf{r})$}

\vspace{1em}

\includegraphics[width=\linewidth,
    height=1.61in]{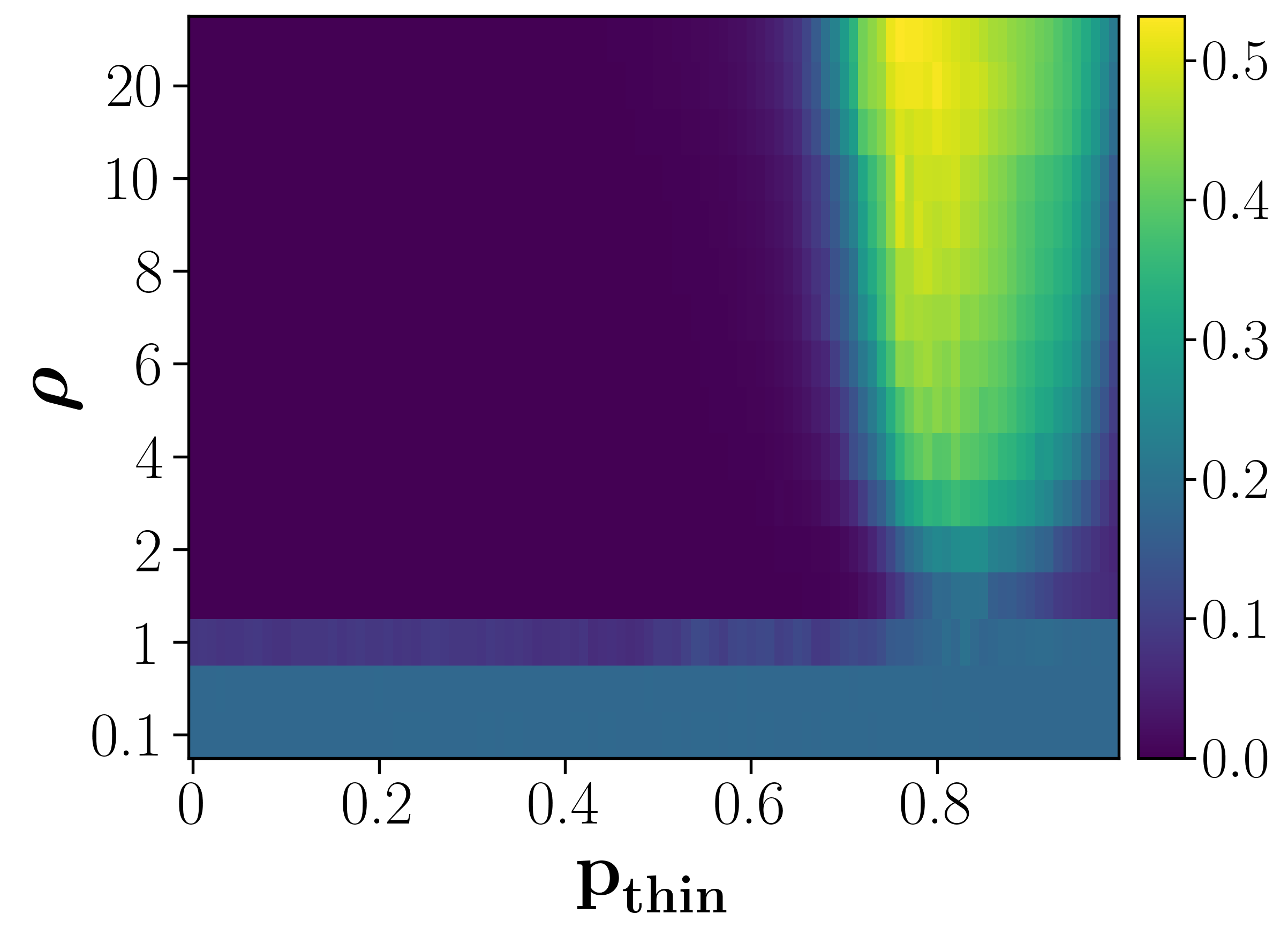}
\subcaption{Rank Diversity: $D_c(\mathbf{r})$}
\end{minipage}
}
\caption{\textcolor{black}{Reservoir performance for the Thomas system across the same $(p_{\mathrm{thin}},\rho)$ sweep and trial protocol as in Figure~\ref{fig:11}. As in the Lorenz case, high VPT occurs in both the classical regime (weaker thinning, lower $\rho$) and thinned regime (stronger thinning, higher $\rho$) although here the thinned regime produces higher VPT than the classical regime.}\label{fig:13.0}}
\end{figure*}

The diversity measures help distinguish these two high-performance regimes. Spatial diversity is elevated in both regions, although its support within the classical regime is more localized. Rate diversity is most strongly concentrated within the thinned regime and provides comparatively little indication of the classical regime. Spectral diversity exhibits the opposite behavior, attaining its largest values primarily within the classical regime while remaining comparatively low throughout much of the thinned regime. Rank diversity more closely resembles the trajectory-based measures, highlighting the thinned regime while also remaining elevated in portions of the low-\(\rho\) region where predictive performance is poor.

These observations suggest that the classical and thinned regimes of the Lorenz system achieve strong predictive performance through different forms of reservoir expressivity. More broadly, the existence of two disconnected high-performance regions provides further evidence that predictive accuracy is governed by the interplay between spectral scaling and network structure rather than by either quantity in isolation.

\textcolor{black}{For both the Rössler and Thomas systems, we also observe regions of high forecasting performance including a classical regime with relatively dense connectivity and lower spectral scaling, and a thinned regime with sparser connectivity and higher spectral scaling. These can be seen in Figures \ref{fig:11.0} and \ref{fig:13.0}, which are analogous to Figure \ref{fig:11}. For the Rössler and Thomas systems we use the following parameterizations, which are known to produce chaotic dynamics \cite{Rossler1976,Thomas1999}:
\begin{equation}
\begin{aligned}
\text{\textit{R\"ossler system}:}\qquad
\dot{x} &= -y-z,\\
\dot{y} &= x+0.2y,\\
\dot{z} &= 0.2+z(x-5.7),
\end{aligned}
\end{equation}
and
\begin{equation}\label{eq:chaos3}
\begin{aligned}
\text{\textit{Thomas system}:}\qquad
\dot{x} &= \sin(y)-0.1998x,\\
\dot{y} &= \sin(z)-0.1998y,\\
\dot{z} &= \sin(x)-0.1998z.
\end{aligned}
\end{equation}
For the associated reservoirs we use the same parameters and methods as we did for the Lorenz reservoirs (see the paragraph with Equations \eqref{eq:param1}-\eqref{eq:param2} and the two following paragraphs).} \textcolor{black}{A consolidated table of the reservoir, training, and forecast parameters used for the Lorenz, R\"ossler, and Thomas experiments is provided in the
supplementary material (see Table~S1).} 

\textcolor{black}{All three systems exhibit two shared high-performance regimes: the classical regime and the thinned regime. These same two regimes are also observed at the lower error thresholds \(\epsilon=0.5\) and \(1\), indicating that they persist as the threshold varies. The R\"ossler attractor also exhibits an additional high-performance island at high spectral radius and moderate thinning; no comparable island is observed for the Lorenz or Thomas systems over the parameter ranges considered.}

\textcolor{black}{In the Thomas system, the thinned regime produces a noticeably higher VPT than the classical regime. Yet the consistency and diversity proxies for VPT are quite similar across the three systems, suggesting that these measures capture response characteristics that vary less across systems than VPT does. In particular, these proxies do not account for the additional R\"ossler island or the difference in VPT between the Thomas regimes. This suggests that the high-performance landscape depends on system-specific interactions that are not captured by the proxies considered here. Identifying the dynamical features responsible for the R\"ossler island remains an open question, as does whether other measures of stability or expressivity can better distinguish forecasting performance across systems.}

\textcolor{black}{Figure S2 in the supplementary material compares the true trajectories over the Lorenz, R\"ossler, and Thomas systems with forecasts across the classical, transition, and thinned regimes. The reconstructed attractors resemble the true attractors in the classical and thinned regimes, but differ substantially in the transition region.}

\textcolor{black}{To assess the influence of the inserted two-cycle in our setup, we repeated the numerical experiments using a control in which the cycle was used only for spectral normalization then removed before reservoir training and forecasting. We find that the resulting VPT landscapes for the three systems were nearly indistinguishable from the originals (Figures \ref{fig:11}(a), \ref{fig:11.0}(a), \ref{fig:13.0}(a)) having a Pearson correlation of more than $0.99$ for each of the three sytems. More importantly, the high-performance thinned regime persisted, indicating that the inserted cycle is not responsible for the observed behavior.}

Figure~\ref{fig:scores_correlation_all_p_thin} shows how the correlation between VPT and the candidate proxy measures varies for the Lorenz system as the reservoir is progressively thinned. \textcolor{black}{For each fixed value of $p_{\mathrm{thin}}$, the Pearson correlation between mean VPT and each mean proxy measure is computed across the 16 spectral radii. Thus, the figure characterizes how the relationship between predictive performance and the candidate proxies change across spectral radii with thinning. Although these correlations do not capture the full two-dimensional dependence of VPT on $(p_{thin},\rho)$ that can be seen in Figure \ref{fig:11}(a), they provide a useful summary of the predictive relevance of each proxy within different thinning regimes.}

For small values of \(p_{\mathrm{thin}}\), corresponding to the classical regime, consistency exhibits the strongest correlation with VPT, remaining near \(0.5\) over a broad range of thinning values. Spatial diversity also performs well and in fact briefly exceeds consistency, reaching the largest positive correlation attained by any proxy in this regime. Spectral diversity displays a more moderate but overall positive correlation, while rate and rank diversity are anticorrelated with VPT. This suggests that within the classical regime, consistency and spatial diversity provide the most informative indicators of predictive performance although consistency begins to drop at the transition between the two regimes.

A markedly different picture emerges as \(p_{\mathrm{thin}}\) approaches the transition region near \(p_{\mathrm{thin}}\approx0.75\). At this point the correlation associated with every proxy changes rapidly, reflecting the emergence of the high-performance thinned regime observed in the top right of Figure~\ref{fig:11}(a). Most notably, consistency undergoes a dramatic reversal, falling from one of the strongest positive correlations to a strongly negative correlation. Spectral diversity exhibits an even more pronounced decline, eventually approaching \(-1\), indicating that the features it captures become increasingly misaligned with predictive performance in the thinned regime.

In contrast, spatial, rate, and rank diversity all become substantially more informative after the transition. Spatial diversity experiences the smallest deterioration near the transition and subsequently rises toward nearly perfect correlation with VPT. Rate and rank diversity display an even more dramatic reversal, changing from weak or negative correlations in the classical regime to some of the strongest positive correlations in the thinned regime.

Taken together, these results suggest that the predictive relevance of a proxy depends strongly on the underlying regime. Consistency is most informative in the classical regime, whereas several of the diversity measures, particularly the trajectory-based measures, become substantially more informative in the thinned regime. More broadly, the figure reinforces the notion that no single proxy captures predictive performance uniformly across the entire parameter space. Instead, the relationship between forecasting accuracy and internal reservoir statistics depends strongly on the balance between connectivity and spectral scaling, with different measures becoming informative in different regions of the parameter space.

\section{Conclusion and Outlook}\label{sec:conc}

This work investigates how effective network structure influences the interplay between stability and expressivity in reservoir computers and how this interplay influences the predictive performance of reservoir computers. By introducing response diversity measures alongside classical notions of consistency, we observe that accurate forecasting is not explained by stability alone, but instead depends on how stability and expressivity jointly emerge from the underlying reservoir architecture. 

In this direction our analysis identifies \textcolor{black}{both the effective gain parameter $\mathcal{G}=\rho\|\mathbf{A}\|_2$ and the effective connectivity parameter, $\mathcal{C}=\rho s_{min}(\mathbf{A})$, that influences consistency and diversity; respectively}. Our analysis reveals two distinct regimes of high forecasting accuracy, the classical regime and a thinned regime, arising from fundamentally different structural configurations. Although both regimes exhibit strong consistency, they are distinguished by different forms of response diversity, suggesting that successful training of reservoir computers can be achieved through multiple structural/dynamical mechanisms.

We note that similar patterns in consistency and diversity are observed \textcolor{black}{in each of the chaotic systems we consider.} While the precise structure of the high-performance regions differs across systems there are islands of high performance separated by areas of low performance. Moreover, the behavior of the consistency and diversity measures is remarkably similar across attractors, suggesting that \textcolor{black}{stability- and expressivity-measures vary less than VPT from system to system.} 

\textcolor{black}{An open question is why this is the case as well as whether measures exist that are more system dependent.} If so, such measures could provide deeper insight into the structural/dynamical features that support successful learning of time-dependent signals.

Second, the existence of multiple high-performance regimes raises questions about representation and learning of time-dependent processes. Different regions of parameter space favor different diversity measures, suggesting that effective reservoirs can be created through distinct mechanisms. Understanding why these regions arise, and what they reveal, remains a related and open direction for future research.

Finally, the identification of the thinned regime suggests a potential computational advantage for reservoir design. Thinning effectively decomposes a reservoir into weakly interacting sub-reservoirs that can, in principle, be processed independently. This could be leveraged to allow for parallelized training of reservoir computers, reducing computational cost.

\section*{Supplementary Material}
\textcolor{black}{See supplementary material at [URL will be inserted by AIP] for Table~S1, which summarizes the reservoir, training, and forecast parameters used in the Lorenz, R\"ossler, and Thomas experiments, and Figure~S2, which compares the true trajectories with closed-loop forecasts across the classical, transition, and thinned regimes. The reconstructed attractors closely resemble the true attractors in the classical and thinned regimes, but show little resemblance in the transition region.}

\section{Data Availability Statement}
The data that support the findings of this study are openly available in following GitHub repositories \cite{Passey_ChaosReservoir, Passey_Rescomp, seyfdall_thinned_rescomp}.

\section{Funding}
B.Z.W. and D.S. were partially supported by the NSF grant \#2205837 in Applied Mathematics. 

\appendix

\section{Proof of Diversity Collapse}
\label{app:diversity-collapse-proof}

Here we prove Corollary~\ref{cor:collapse}. Assuming the hypotheses of
Theorem~\ref{thm:3}, suppose that $\textcolor{black}{\mathbf r_{\epsilon}(t_0)=\mathbf r(t_0)}\in\Omega_\varepsilon^+$.
As $\Omega_\varepsilon^+$ is forward invariant,
\[
1-\varepsilon\le r_i(t)\le 1,
\qquad t\ge t_0,\quad i=1,\ldots,n.
\]
We first estimate the diversity scores over $[t_0,T]$.

For spatial diversity, if $t\ge t_0$ then
\[
\bigl\|r_i(t)|-|r_j(t)|\bigr|
=
|r_i(t)-r_j(t)|
\le \varepsilon.
\]
Averaging over time and node pairs yields
\[
D_s(\mathbf r;[t_0,T])\le \varepsilon.
\]

For rate diversity, it follows from the proof of Theorem~\ref{thm:3} that
\[
\tanh\bigl(\rho(A\mathbf r(t))_i+
\sigma(W_{\mathrm{in}}\mathbf u(t))_i\bigr)\in[1-\varepsilon,1],
\qquad t\ge t_0.
\]
Since $r_i(t)\in[1-\varepsilon,1]$, Equation \eqref{eq:1} implies
\[
|r_i'(t)|
=
\gamma\left|
-r_i(t)+
\tanh\bigl(\rho(A\mathbf r(t))_i+
\sigma(W_{\mathrm{in}}\mathbf u(t))_i\bigr)
\right|
\le \gamma\varepsilon.
\]
Therefore $\bigl\|r_i'(t)|-|r_j'(t)|\bigr|\le\gamma\varepsilon$, and hence
\[
D_r(\mathbf r;[t_0,T])\le \gamma\varepsilon.
\]

Now consider the matrix-based measures.
Let $R_{t_0,T}\in\mathbb R^{n\times m}$ be the response matrix formed by
sampling $\mathbf r(t)$ on $[t_0,T]$, with columns corresponding to sampled
times. Let $J=\mathbf 1_n\mathbf 1_m^\top$ where $\mathbf{1}_\ell$ is the $\ell$-length vector of all ones. Write $R_{t_0,T}=J+E$.
Since every entry
of $R_{t_0,T}$ lies in $[1-\varepsilon,1]$, we have
$\|E\|_F\le\sqrt{mn}\varepsilon$. Also, $J$ has rank one and
$\|J\|_2=\sqrt{mn}$.

For spectral diversity,
\[
D_\sigma(R_{t_0,T})
=
\frac{1}{\kappa(R_{t_0,T})}
=
\frac{\sigma_{n}(R_{t_0,T})}{\sigma_{1}(R_{t_0,T})}
\]
where $\sigma_1$ and $\sigma_n$ are the largest and smallest singular values, respectively.
If $R_{t_0,T}$ is rank deficient, then $D_\sigma(R_{t_0,T})=0$. Otherwise,
Weyl's inequality gives
\[
\sigma_{n}(R_{t_0,T})\le \|E\|_2\le \|E\|_F
\]
and
\[
\sigma_{1}(R_{t_0,T})
\ge
\sigma_{1}(J)-\|E\|_2
\ge
\sqrt{mn}-\|E\|_F.
\]
Thus, for $0<\varepsilon\le 1/2$,
\[
D_\sigma(R_{t_0,T})
\le
\frac{\|E\|_F}{\sqrt{mn}-\|E\|_F}
\le
\frac{\varepsilon}{1-\varepsilon}
\le
2\varepsilon.
\]

For rank diversity,
\[
D_c(R_{t_0,T})
=
\frac{\|R_{t_0,T}\|_F^2}{\|R_{t_0,T}\|_2^2}-1
=
\frac{\sum_{j\ge2}\sigma_j(R_{t_0,T})^2}{\sigma_1(R_{t_0,T})^2}
\]
where $\sigma_j$ is the $j$th singular value. Since $J$ has rank one, the Eckart--Young theorem gives
\[
\sum_{j\ge2}\sigma_j(R_{t_0,T})^2
\le
\|R_{t_0,T}-J\|_F^2
=
\|E\|_F^2.
\]
As
$\sigma_1(R_{t_0,T})\ge\sqrt{mn}-\|E\|_F$ then
\[
D_c(R_{t_0,T})
\le
\frac{\|E\|_F^2}{(\sqrt{mn}-\|E\|_F)^2}
\le
\left(\frac{\varepsilon}{1-\varepsilon}\right)^2
\le
4\varepsilon^2
\le
4\varepsilon.
\]
Hence, over the interval $[t_0,T]$,
\[
D(\mathbf r;[t_0,T])\le C\varepsilon,
\qquad
D\in\{D_s,D_r,D_\sigma,D_c\},
\]
where $C$ depends only on the chosen diversity measure.

It remains to justify the asymptotic statement when the diversity scores are
computed over the full interval $[0,T]$. Note the transient interval $[0,t_0]$ has
finite length, while the interval $[t_0,T]$ grows without bound as $T\rightarrow\infty$.

For spatial diversity, define
\[
M_s=
\sup_{0\le t\le t_0}\max_{i<j}
\bigl\|r_i(t)|-|r_j(t)|\bigr|.
\]
Then
\[
D_s(\mathbf r;[0,T])
\le
\frac{M_s t_0}{T}
+
\frac{T-t_0}{T}\varepsilon
\]
implying
\[
\limsup_{T\to\infty}D_s(\mathbf r;[0,T])\le \varepsilon.
\]
Similarly, for the rate measure, defining
\[
M_r=
\sup_{0\le t\le t_0}\max_{i<j}
\bigl\|r_i'(t)|-|r_j'(t)|\bigr|,
\]
we obtain
\[
D_r(\mathbf r;[0,T])
\le
\frac{M_r t_0}{T}
+
\frac{T-t_0}{T}\gamma\varepsilon,
\]
and hence
\[
\limsup_{T\to\infty}D_r(\mathbf r;[0,T])\le \gamma\varepsilon.
\]

For the matrix-based measures, let $R_T\in\mathbb R^{n\times m(T)}$ be the reservoir responses sampled
uniformly on $[0,T]$, with columns corresponding to sampled reservoir states
and rows corresponding to nodes. Let $m_0(T)$ be the number of columns sampled
before $t_0$, and write $R_T=J_T+E_T$, where
$J_T=\mathbf 1_n\mathbf 1_{m(T)}^\top$. Since the sampling interval has length $\tau$,
\[
m_0(T)\le \left\lceil \frac{t_0}{\tau}\right\rceil+1,
\qquad
m(T)\ge \left\lfloor \frac{T}{\tau}\right\rfloor,
\qquad
\frac{m_0(T)}{m(T)}\to0.
\]
Let
\[
M_R=\sup_{0\le t\le t_0}\max_{1\le i\le n}|r_i(t)-1|.
\]
The transient columns satisfy $|(E_{T})_{ij}|\le M_R$, while the post-entry columns
satisfy $|(E_{T})_{ij}|\le\varepsilon$. Therefore
\[
\|E_T\|_F^2
\le nM_R^2m_0(T)+n\varepsilon^2(m(T)-m_0(T)).
\]
Since $\|J_T\|_F=\|J_T\|_2=\sqrt{nm(T)}$, define
\[
\nu_T:=\frac{\|E_T\|_F}{\|J_T\|_F}
=
\frac{\|E_T\|_F}{\sqrt{nm(T)}}.
\]
Then
\[
\nu_T
\le
\left(
M_R^2\frac{m_0(T)}{m(T)}+\varepsilon^2
\right)^{1/2},
\qquad
\limsup_{T\to\infty}\nu_T\le\varepsilon.
\]
As on the interval $[t_0,T]$, Weyl's inequality gives
\[
\sigma_{\min}(R_T)\le \|E_T\|_F,
\qquad
\sigma_{\max}(R_T)\ge \sqrt{nm(T)}-\|E_T\|_F.
\]
Thus, whenever $\nu_T<1$,
\[
D_\sigma(R_T)
=
\frac{\sigma_{\min}(R_T)}{\sigma_{\max}(R_T)}
\le
\frac{\nu_T}{1-\nu_T}.
\]
Again, as $J_T$ has rank one, the Eckart--Young theorem yields
\[
D_c(R_T)
\le
\frac{\|E_T\|_F^2}{(\sqrt{nm(T)}-\|E_T\|_F)^2}
=
\left(\frac{\nu_T}{1-\nu_T}\right)^2.
\]
Thus, for $0<\varepsilon\le1/2$,
\begin{align*}
\limsup_{T\to\infty}D_\sigma(R_T)&\le \frac{\varepsilon}{1-\varepsilon}
\le 2\varepsilon; \text{ and }\\
\limsup_{T\to\infty}D_c(R_T)&\le
\left(\frac{\varepsilon}{1-\varepsilon}\right)^2
\le 4\varepsilon^2.
\end{align*}

Therefore, for each diversity measure,
\[
\limsup_{T\to\infty}D(\mathbf r;[0,T])
\le
C\varepsilon.
\]
Letting $\varepsilon\to0$ gives
\[
\lim_{\varepsilon\to0}
\limsup_{T\to\infty}
D(\mathbf r;[0,T])
=
0,
\qquad
D\in\{D_s,D_r,D_\sigma,D_c\}.
\]
This proves Corollary~\ref{cor:collapse}.
\qed

%\nocite{*}
\bibliography{aipsamp}

\begin{thebibliography}{35}%
\makeatletter
\providecommand \@ifxundefined [1]{%
 \@ifx{#1\undefined}
}%
\providecommand \@ifnum [1]{%
 \ifnum #1\expandafter \@firstoftwo
 \else \expandafter \@secondoftwo
 \fi
}%
\providecommand \@ifx [1]{%
 \ifx #1\expandafter \@firstoftwo
 \else \expandafter \@secondoftwo
 \fi
}%
\providecommand \natexlab [1]{#1}%
\providecommand \enquote  [1]{``#1''}%
\providecommand \bibnamefont  [1]{#1}%
\providecommand \bibfnamefont [1]{#1}%
\providecommand \citenamefont [1]{#1}%
\providecommand \href@noop [0]{\@secondoftwo}%
\providecommand \href [0]{\begingroup \@sanitize@url \@href}%
\providecommand \@href[1]{\@@startlink{#1}\@@href}%
\providecommand \@@href[1]{\endgroup#1\@@endlink}%
\providecommand \@sanitize@url [0]{\catcode `\\12\catcode `\$12\catcode `\&12\catcode `\#12\catcode `\^12\catcode `\_12\catcode `\%12\relax}%
\providecommand \@@startlink[1]{}%
\providecommand \@@endlink[0]{}%
\providecommand \url  [0]{\begingroup\@sanitize@url \@url }%
\providecommand \@url [1]{\endgroup\@href {#1}{\urlprefix }}%
\providecommand \urlprefix  [0]{URL }%
\providecommand \Eprint [0]{\href }%
\providecommand \doibase [0]{http://dx.doi.org/}%
\providecommand \selectlanguage [0]{\@gobble}%
\providecommand \bibinfo  [0]{\@secondoftwo}%
\providecommand \bibfield  [0]{\@secondoftwo}%
\providecommand \translation [1]{[#1]}%
\providecommand \BibitemOpen [0]{}%
\providecommand \bibitemStop [0]{}%
\providecommand \bibitemNoStop [0]{.\EOS\space}%
\providecommand \EOS [0]{\spacefactor3000\relax}%
\providecommand \BibitemShut  [1]{\csname bibitem#1\endcsname}%
\let\auto@bib@innerbib\@empty
%</preamble>
\bibitem [{\citenamefont {Jaeger}(2001)}]{Jaeger2001}%
  \BibitemOpen
  \bibfield  {author} {\bibinfo {author} {\bibfnamefont {H.}~\bibnamefont {Jaeger}},\ }\bibfield  {title} {\enquote {\bibinfo {title} {The ``echo state'' approach to analysing and training recurrent neural networks},}\ }\href@noop {} {\bibfield  {journal} {\bibinfo  {journal} {German National Research Center for Information Technology GMD Technical Report}\ }\textbf {\bibinfo {volume} {148}} (\bibinfo {year} {2001})}\BibitemShut {NoStop}%
\bibitem [{\citenamefont {Maass}, \citenamefont {Natschl{\"a}ger},\ and\ \citenamefont {Markram}(2002)}]{Maass2002}%
  \BibitemOpen
  \bibfield  {author} {\bibinfo {author} {\bibfnamefont {W.}~\bibnamefont {Maass}}, \bibinfo {author} {\bibfnamefont {T.}~\bibnamefont {Natschl{\"a}ger}}, \ and\ \bibinfo {author} {\bibfnamefont {H.}~\bibnamefont {Markram}},\ }\bibfield  {title} {\enquote {\bibinfo {title} {Real-time computing without stable states: a new framework for neural computation based on perturbations},}\ }\href@noop {} {\bibfield  {journal} {\bibinfo  {journal} {Neural Computation}\ }\textbf {\bibinfo {volume} {14}},\ \bibinfo {pages} {2531--2560} (\bibinfo {year} {2002})}\BibitemShut {NoStop}%
\bibitem [{\citenamefont {Tanaka}\ \emph {et~al.}(2019)\citenamefont {Tanaka}, \citenamefont {Yamane}, \citenamefont {H{\'e}roux}, \citenamefont {Nakane}, \citenamefont {Kanazawa}, \citenamefont {Takeda}, \citenamefont {Numata}, \citenamefont {Nakano},\ and\ \citenamefont {Hirose}}]{Tanaka2019}%
  \BibitemOpen
  \bibfield  {author} {\bibinfo {author} {\bibfnamefont {G.}~\bibnamefont {Tanaka}}, \bibinfo {author} {\bibfnamefont {T.}~\bibnamefont {Yamane}}, \bibinfo {author} {\bibfnamefont {J.~B.}\ \bibnamefont {H{\'e}roux}}, \bibinfo {author} {\bibfnamefont {R.}~\bibnamefont {Nakane}}, \bibinfo {author} {\bibfnamefont {N.}~\bibnamefont {Kanazawa}}, \bibinfo {author} {\bibfnamefont {S.}~\bibnamefont {Takeda}}, \bibinfo {author} {\bibfnamefont {H.}~\bibnamefont {Numata}}, \bibinfo {author} {\bibfnamefont {D.}~\bibnamefont {Nakano}}, \ and\ \bibinfo {author} {\bibfnamefont {A.}~\bibnamefont {Hirose}},\ }\bibfield  {title} {\enquote {\bibinfo {title} {Recent advances in physical reservoir computing: A review},}\ }\href {\doibase 10.1016/j.neunet.2019.03.005} {\bibfield  {journal} {\bibinfo  {journal} {Neural Networks}\ }\textbf {\bibinfo {volume} {115}},\ \bibinfo {pages} {100--123} (\bibinfo {year} {2019})}\BibitemShut {NoStop}%
\bibitem [{\citenamefont {Pathak}\ \emph {et~al.}(2018)\citenamefont {Pathak}, \citenamefont {Hunt}, \citenamefont {Girvan}, \citenamefont {Lu},\ and\ \citenamefont {Ott}}]{Pathak2018Phys}%
  \BibitemOpen
  \bibfield  {author} {\bibinfo {author} {\bibfnamefont {J.}~\bibnamefont {Pathak}}, \bibinfo {author} {\bibfnamefont {B.}~\bibnamefont {Hunt}}, \bibinfo {author} {\bibfnamefont {M.}~\bibnamefont {Girvan}}, \bibinfo {author} {\bibfnamefont {Z.}~\bibnamefont {Lu}}, \ and\ \bibinfo {author} {\bibfnamefont {E.}~\bibnamefont {Ott}},\ }\bibfield  {title} {\enquote {\bibinfo {title} {Model-free prediction of large spatiotemporally chaotic systems from data: A reservoir computing approach},}\ }\href {\doibase 10.1103/PhysRevLett.120.024102} {\bibfield  {journal} {\bibinfo  {journal} {Physical Review Letters}\ }\textbf {\bibinfo {volume} {120}},\ \bibinfo {pages} {024102} (\bibinfo {year} {2018})}\BibitemShut {NoStop}%
\bibitem [{\citenamefont {Lu}, \citenamefont {Hunt},\ and\ \citenamefont {Ott}(2018)}]{lu2018attractor}%
  \BibitemOpen
  \bibfield  {author} {\bibinfo {author} {\bibfnamefont {Z.}~\bibnamefont {Lu}}, \bibinfo {author} {\bibfnamefont {B.~R.}\ \bibnamefont {Hunt}}, \ and\ \bibinfo {author} {\bibfnamefont {E.}~\bibnamefont {Ott}},\ }\bibfield  {title} {\enquote {\bibinfo {title} {Attractor reconstruction by machine learning},}\ }\href {\doibase 10.1063/1.5039508} {\bibfield  {journal} {\bibinfo  {journal} {Chaos: An Interdisciplinary Journal of Nonlinear Science}\ }\textbf {\bibinfo {volume} {28}},\ \bibinfo {pages} {061104} (\bibinfo {year} {2018})}\BibitemShut {NoStop}%
\bibitem [{\citenamefont {Gauthier}\ \emph {et~al.}(2021)\citenamefont {Gauthier}, \citenamefont {Bollt}, \citenamefont {Griffith},\ and\ \citenamefont {Barbosa}}]{Gauthier2021}%
  \BibitemOpen
  \bibfield  {author} {\bibinfo {author} {\bibfnamefont {D.~J.}\ \bibnamefont {Gauthier}}, \bibinfo {author} {\bibfnamefont {E.}~\bibnamefont {Bollt}}, \bibinfo {author} {\bibfnamefont {A.}~\bibnamefont {Griffith}}, \ and\ \bibinfo {author} {\bibfnamefont {W.~A.~S.}\ \bibnamefont {Barbosa}},\ }\bibfield  {title} {\enquote {\bibinfo {title} {Next generation reservoir computing},}\ }\href {\doibase 10.1038/s41467-021-25801-2} {\bibfield  {journal} {\bibinfo  {journal} {Nature Communications}\ }\textbf {\bibinfo {volume} {12}},\ \bibinfo {pages} {5564} (\bibinfo {year} {2021})}\BibitemShut {NoStop}%
\bibitem [{\citenamefont {Barbosa}\ and\ \citenamefont {Gauthier}(2022)}]{Barbosa2022}%
  \BibitemOpen
  \bibfield  {author} {\bibinfo {author} {\bibfnamefont {W.~A.~S.}\ \bibnamefont {Barbosa}}\ and\ \bibinfo {author} {\bibfnamefont {D.~J.}\ \bibnamefont {Gauthier}},\ }\bibfield  {title} {\enquote {\bibinfo {title} {Learning spatiotemporal chaos using next-generation reservoir computing},}\ }\href {\doibase 10.1063/5.0098707} {\bibfield  {journal} {\bibinfo  {journal} {Chaos: An Interdisciplinary Journal of Nonlinear Science}\ }\textbf {\bibinfo {volume} {32}},\ \bibinfo {pages} {093137} (\bibinfo {year} {2022})}\BibitemShut {NoStop}%
\bibitem [{\citenamefont {Manevitz}\ and\ \citenamefont {Hazan}(2010)}]{Manevitz2010}%
  \BibitemOpen
  \bibfield  {author} {\bibinfo {author} {\bibfnamefont {L.}~\bibnamefont {Manevitz}}\ and\ \bibinfo {author} {\bibfnamefont {H.}~\bibnamefont {Hazan}},\ }\bibfield  {title} {\enquote {\bibinfo {title} {Stability and topology in reservoir computing},}\ }in\ \href@noop {} {\emph {\bibinfo {booktitle} {Advances in Soft Computing}}}\ (\bibinfo  {publisher} {Springer Berlin Heidelberg},\ \bibinfo {address} {Berlin, Heidelberg},\ \bibinfo {year} {2010})\ pp.\ \bibinfo {pages} {245--256}\BibitemShut {NoStop}%
\bibitem [{\citenamefont {Kawai}, \citenamefont {Park},\ and\ \citenamefont {Asada}(2019)}]{Kawai2019}%
  \BibitemOpen
  \bibfield  {author} {\bibinfo {author} {\bibfnamefont {Y.}~\bibnamefont {Kawai}}, \bibinfo {author} {\bibfnamefont {J.}~\bibnamefont {Park}}, \ and\ \bibinfo {author} {\bibfnamefont {M.}~\bibnamefont {Asada}},\ }\bibfield  {title} {\enquote {\bibinfo {title} {A small-world topology enhances the echo state property and signal propagation in reservoir computing},}\ }\href {\doibase 10.1016/j.neunet.2019.01.002} {\bibfield  {journal} {\bibinfo  {journal} {Neural Networks}\ }\textbf {\bibinfo {volume} {112}},\ \bibinfo {pages} {15--23} (\bibinfo {year} {2019})}\BibitemShut {NoStop}%
\bibitem [{\citenamefont {Rodriguez}, \citenamefont {Izquierdo},\ and\ \citenamefont {Ahn}(2019)}]{Rodriguez2019}%
  \BibitemOpen
  \bibfield  {author} {\bibinfo {author} {\bibfnamefont {N.}~\bibnamefont {Rodriguez}}, \bibinfo {author} {\bibfnamefont {E.}~\bibnamefont {Izquierdo}}, \ and\ \bibinfo {author} {\bibfnamefont {Y.-Y.}\ \bibnamefont {Ahn}},\ }\bibfield  {title} {\enquote {\bibinfo {title} {Optimal modularity and memory capacity of neural reservoirs},}\ }\href {\doibase 10.1162/netn_a_00082} {\bibfield  {journal} {\bibinfo  {journal} {Network Neuroscience}\ }\textbf {\bibinfo {volume} {3}},\ \bibinfo {pages} {551--566} (\bibinfo {year} {2019})}\BibitemShut {NoStop}%
\bibitem [{\citenamefont {Damicelli}, \citenamefont {Hilgetag},\ and\ \citenamefont {Goulas}(2021)}]{Damicelli2021}%
  \BibitemOpen
  \bibfield  {author} {\bibinfo {author} {\bibfnamefont {F.}~\bibnamefont {Damicelli}}, \bibinfo {author} {\bibfnamefont {C.}~\bibnamefont {Hilgetag}}, \ and\ \bibinfo {author} {\bibfnamefont {A.}~\bibnamefont {Goulas}},\ }\href {\doibase 10.1101/2021.01.22.427750} {\enquote {\bibinfo {title} {Brain connectivity meets reservoir computing},}\ } (\bibinfo {year} {2021})\BibitemShut {NoStop}%
\bibitem [{\citenamefont {Canaday}, \citenamefont {Pomerance},\ and\ \citenamefont {Gauthier}(2020)}]{Canaday2020}%
  \BibitemOpen
  \bibfield  {author} {\bibinfo {author} {\bibfnamefont {D.}~\bibnamefont {Canaday}}, \bibinfo {author} {\bibfnamefont {A.}~\bibnamefont {Pomerance}}, \ and\ \bibinfo {author} {\bibfnamefont {D.}~\bibnamefont {Gauthier}},\ }\href@noop {} {\enquote {\bibinfo {title} {Model-free control of dynamical systems with deep reservoir computing},}\ } (\bibinfo {year} {2020})\BibitemShut {NoStop}%
\bibitem [{\citenamefont {Yadav}, \citenamefont {Sinha},\ and\ \citenamefont {Stender}(2025)}]{Yadav2025Evolution}%
  \BibitemOpen
  \bibfield  {author} {\bibinfo {author} {\bibfnamefont {M.}~\bibnamefont {Yadav}}, \bibinfo {author} {\bibfnamefont {S.}~\bibnamefont {Sinha}}, \ and\ \bibinfo {author} {\bibfnamefont {M.}~\bibnamefont {Stender}},\ }\bibfield  {title} {\enquote {\bibinfo {title} {Evolution beats random chance: Performance-dependent network evolution for enhanced computational capacity},}\ }\href {\doibase 10.1103/PhysRevE.111.014320} {\bibfield  {journal} {\bibinfo  {journal} {Physical Review E}\ }\textbf {\bibinfo {volume} {111}},\ \bibinfo {pages} {014320} (\bibinfo {year} {2025})}\BibitemShut {NoStop}%
\bibitem [{\citenamefont {Yadav}\ and\ \citenamefont {Stender}(2025)}]{Yadav2025Pruning}%
  \BibitemOpen
  \bibfield  {author} {\bibinfo {author} {\bibfnamefont {M.}~\bibnamefont {Yadav}}\ and\ \bibinfo {author} {\bibfnamefont {M.}~\bibnamefont {Stender}},\ }\bibfield  {title} {\enquote {\bibinfo {title} {Task-specific node pruning enhances computational efficiency of reservoir computing networks},}\ }\href {\doibase 10.1063/5.0273535} {\bibfield  {journal} {\bibinfo  {journal} {Chaos}\ }\textbf {\bibinfo {volume} {35}},\ \bibinfo {pages} {083123} (\bibinfo {year} {2025})}\BibitemShut {NoStop}%
\bibitem [{\citenamefont {Houben}\ \emph {et~al.}(2026)\citenamefont {Houben}, \citenamefont {Haeb}, \citenamefont {Garcia-Ojalvo},\ and\ \citenamefont {Soriano}}]{Houben2026}%
  \BibitemOpen
  \bibfield  {author} {\bibinfo {author} {\bibfnamefont {A.~M.}\ \bibnamefont {Houben}}, \bibinfo {author} {\bibfnamefont {A.-C.}\ \bibnamefont {Haeb}}, \bibinfo {author} {\bibfnamefont {J.}~\bibnamefont {Garcia-Ojalvo}}, \ and\ \bibinfo {author} {\bibfnamefont {J.}~\bibnamefont {Soriano}},\ }\bibfield  {title} {\enquote {\bibinfo {title} {Reservoir computing in simulated neuronal cultures: Effect of network structure},}\ }\href {\doibase 10.1063/5.0278517} {\bibfield  {journal} {\bibinfo  {journal} {Chaos}\ }\textbf {\bibinfo {volume} {36}},\ \bibinfo {pages} {023126} (\bibinfo {year} {2026})}\BibitemShut {NoStop}%
\bibitem [{\citenamefont {Carroll}\ and\ \citenamefont {Pecora}(2019)}]{CarrollPecora2019}%
  \BibitemOpen
  \bibfield  {author} {\bibinfo {author} {\bibfnamefont {T.~L.}\ \bibnamefont {Carroll}}\ and\ \bibinfo {author} {\bibfnamefont {L.~M.}\ \bibnamefont {Pecora}},\ }\bibfield  {title} {\enquote {\bibinfo {title} {Network structure effects in reservoir computers},}\ }\href {\doibase 10.1063/1.5097686} {\bibfield  {journal} {\bibinfo  {journal} {Chaos}\ }\textbf {\bibinfo {volume} {29}},\ \bibinfo {pages} {083130} (\bibinfo {year} {2019})}\BibitemShut {NoStop}%
\bibitem [{\citenamefont {Platt}\ \emph {et~al.}(2021)\citenamefont {Platt}, \citenamefont {Wong}, \citenamefont {Clark}, \citenamefont {Penny},\ and\ \citenamefont {Abarbanel}}]{Platt2021}%
  \BibitemOpen
  \bibfield  {author} {\bibinfo {author} {\bibfnamefont {J.~A.}\ \bibnamefont {Platt}}, \bibinfo {author} {\bibfnamefont {A.~S.}\ \bibnamefont {Wong}}, \bibinfo {author} {\bibfnamefont {R.}~\bibnamefont {Clark}}, \bibinfo {author} {\bibfnamefont {S.~G.}\ \bibnamefont {Penny}}, \ and\ \bibinfo {author} {\bibfnamefont {H.~D.~I.}\ \bibnamefont {Abarbanel}},\ }\bibfield  {title} {\enquote {\bibinfo {title} {Forecasting using reservoir computing: The role of generalized synchronization},}\ }\href {\doibase 10.1063/5.0068703} {\bibfield  {journal} {\bibinfo  {journal} {Chaos: An Interdisciplinary Journal of Nonlinear Science}\ }\textbf {\bibinfo {volume} {31}},\ \bibinfo {pages} {123118} (\bibinfo {year} {2021})}\BibitemShut {NoStop}%
\bibitem [{\citenamefont {Lymburn}\ \emph {et~al.}(2019{\natexlab{a}})\citenamefont {Lymburn}, \citenamefont {Khor}, \citenamefont {Stemler}, \citenamefont {Corr{\^e}a}, \citenamefont {Small},\ and\ \citenamefont {J{\"u}ngling}}]{Lymburn2019Consistency}%
  \BibitemOpen
  \bibfield  {author} {\bibinfo {author} {\bibfnamefont {T.}~\bibnamefont {Lymburn}}, \bibinfo {author} {\bibfnamefont {A.}~\bibnamefont {Khor}}, \bibinfo {author} {\bibfnamefont {T.}~\bibnamefont {Stemler}}, \bibinfo {author} {\bibfnamefont {D.~C.}\ \bibnamefont {Corr{\^e}a}}, \bibinfo {author} {\bibfnamefont {M.}~\bibnamefont {Small}}, \ and\ \bibinfo {author} {\bibfnamefont {T.}~\bibnamefont {J{\"u}ngling}},\ }\bibfield  {title} {\enquote {\bibinfo {title} {Consistency in echo-state networks},}\ }\href {\doibase 10.1063/1.5079686} {\bibfield  {journal} {\bibinfo  {journal} {Chaos}\ }\textbf {\bibinfo {volume} {29}},\ \bibinfo {pages} {023118} (\bibinfo {year} {2019}{\natexlab{a}})}\BibitemShut {NoStop}%
\bibitem [{\citenamefont {J{\"u}ngling}, \citenamefont {Lymburn},\ and\ \citenamefont {Small}(2022)}]{Jungling2022Hierarchy}%
  \BibitemOpen
  \bibfield  {author} {\bibinfo {author} {\bibfnamefont {T.}~\bibnamefont {J{\"u}ngling}}, \bibinfo {author} {\bibfnamefont {T.}~\bibnamefont {Lymburn}}, \ and\ \bibinfo {author} {\bibfnamefont {M.}~\bibnamefont {Small}},\ }\bibfield  {title} {\enquote {\bibinfo {title} {Consistency hierarchy of reservoir computers},}\ }\href {\doibase 10.1109/TNNLS.2021.3119548} {\bibfield  {journal} {\bibinfo  {journal} {IEEE Transactions on Neural Networks and Learning Systems}\ }\textbf {\bibinfo {volume} {33}},\ \bibinfo {pages} {2586--2595} (\bibinfo {year} {2022})}\BibitemShut {NoStop}%
\bibitem [{\citenamefont {Suetani}\ and\ \citenamefont {Parlitz}(2026)}]{Suetani2026WeakGS}%
  \BibitemOpen
  \bibfield  {author} {\bibinfo {author} {\bibfnamefont {H.}~\bibnamefont {Suetani}}\ and\ \bibinfo {author} {\bibfnamefont {U.}~\bibnamefont {Parlitz}},\ }\bibfield  {title} {\enquote {\bibinfo {title} {Impact of weak generalized synchronization on time series forecasting using reservoir computers},}\ }\href {\doibase 10.1063/5.0283017} {\bibfield  {journal} {\bibinfo  {journal} {Chaos}\ }\textbf {\bibinfo {volume} {36}},\ \bibinfo {pages} {043125} (\bibinfo {year} {2026})}\BibitemShut {NoStop}%
\bibitem [{\citenamefont {Lorenz}(1963)}]{Lorenz1962}%
  \BibitemOpen
  \bibfield  {author} {\bibinfo {author} {\bibfnamefont {E.~N.}\ \bibnamefont {Lorenz}},\ }\bibfield  {title} {\enquote {\bibinfo {title} {Deterministic nonperiodic flow},}\ }\href {\doibase 10.1175/1520-0469(1963)020<0130:DNF>2.0.CO;2} {\bibfield  {journal} {\bibinfo  {journal} {Journal of the Atmospheric Sciences}\ }\textbf {\bibinfo {volume} {20}},\ \bibinfo {pages} {130--141} (\bibinfo {year} {1963})}\BibitemShut {NoStop}%
\bibitem [{\citenamefont {Luko{\v{s}}evi{\v{c}}ius}\ and\ \citenamefont {Jaeger}(2009)}]{Lukosevicius2009}%
  \BibitemOpen
  \bibfield  {author} {\bibinfo {author} {\bibfnamefont {M.}~\bibnamefont {Luko{\v{s}}evi{\v{c}}ius}}\ and\ \bibinfo {author} {\bibfnamefont {H.}~\bibnamefont {Jaeger}},\ }\bibfield  {title} {\enquote {\bibinfo {title} {Reservoir computing approaches to recurrent neural network training},}\ }\href {\doibase 10.1016/j.cosrev.2009.03.005} {\bibfield  {journal} {\bibinfo  {journal} {Computer Science Review}\ }\textbf {\bibinfo {volume} {3}},\ \bibinfo {pages} {127--149} (\bibinfo {year} {2009})}\BibitemShut {NoStop}%
\bibitem [{\citenamefont {Yildiz}, \citenamefont {Jaeger},\ and\ \citenamefont {Kiebel}(2012)}]{Jaeger2012}%
  \BibitemOpen
  \bibfield  {author} {\bibinfo {author} {\bibfnamefont {I.~B.}\ \bibnamefont {Yildiz}}, \bibinfo {author} {\bibfnamefont {H.}~\bibnamefont {Jaeger}}, \ and\ \bibinfo {author} {\bibfnamefont {S.~J.}\ \bibnamefont {Kiebel}},\ }\bibfield  {title} {\enquote {\bibinfo {title} {Re-visiting the echo state property},}\ }\href {\doibase 10.1016/j.neunet.2012.07.005} {\bibfield  {journal} {\bibinfo  {journal} {Neural Networks}\ }\textbf {\bibinfo {volume} {35}},\ \bibinfo {pages} {1--9} (\bibinfo {year} {2012})}\BibitemShut {NoStop}%
\bibitem [{\citenamefont {Manjunath}\ and\ \citenamefont {Jaeger}(2013)}]{Manjunath2013}%
  \BibitemOpen
  \bibfield  {author} {\bibinfo {author} {\bibfnamefont {G.}~\bibnamefont {Manjunath}}\ and\ \bibinfo {author} {\bibfnamefont {H.}~\bibnamefont {Jaeger}},\ }\bibfield  {title} {\enquote {\bibinfo {title} {Echo state property linked to an input: Exploring a fundamental characteristic of recurrent neural networks},}\ }\href {\doibase 10.1162/NECO_a_00411} {\bibfield  {journal} {\bibinfo  {journal} {Neural Computation}\ }\textbf {\bibinfo {volume} {25}},\ \bibinfo {pages} {671--696} (\bibinfo {year} {2013})}\BibitemShut {NoStop}%
\bibitem [{\citenamefont {Ipsen}\ and\ \citenamefont {Saibaba}(2025)}]{Ipsen2025}%
  \BibitemOpen
  \bibfield  {author} {\bibinfo {author} {\bibfnamefont {I.~C.~F.}\ \bibnamefont {Ipsen}}\ and\ \bibinfo {author} {\bibfnamefont {A.~K.}\ \bibnamefont {Saibaba}},\ }\bibfield  {title} {\enquote {\bibinfo {title} {Stable rank and intrinsic dimension of real and complex matrices},}\ }\href {\doibase 10.1137/24M1681537} {\bibfield  {journal} {\bibinfo  {journal} {SIAM Journal on Matrix Analysis and Applications}\ }\textbf {\bibinfo {volume} {46}},\ \bibinfo {pages} {1988--2007} (\bibinfo {year} {2025})}\BibitemShut {NoStop}%
\bibitem [{\citenamefont {Griffith}, \citenamefont {Pomerance},\ and\ \citenamefont {Gauthier}(2019)}]{Griffith2019}%
  \BibitemOpen
  \bibfield  {author} {\bibinfo {author} {\bibfnamefont {A.}~\bibnamefont {Griffith}}, \bibinfo {author} {\bibfnamefont {A.}~\bibnamefont {Pomerance}}, \ and\ \bibinfo {author} {\bibfnamefont {D.}~\bibnamefont {Gauthier}},\ }\bibfield  {title} {\enquote {\bibinfo {title} {Forecasting chaotic systems with very low connectivity reservoir computers},}\ }\href {\doibase 10.1063/1.5120710} {\bibfield  {journal} {\bibinfo  {journal} {Chaos: An Interdisciplinary Journal of Nonlinear Science}\ }\textbf {\bibinfo {volume} {29}},\ \bibinfo {pages} {123108} (\bibinfo {year} {2019})}\BibitemShut {NoStop}%
\bibitem [{\citenamefont {K{\"o}ster}, \citenamefont {Yanchuk},\ and\ \citenamefont {L{\"u}dge}(2022)}]{Koster2022}%
  \BibitemOpen
  \bibfield  {author} {\bibinfo {author} {\bibfnamefont {F.}~\bibnamefont {K{\"o}ster}}, \bibinfo {author} {\bibfnamefont {S.}~\bibnamefont {Yanchuk}}, \ and\ \bibinfo {author} {\bibfnamefont {K.}~\bibnamefont {L{\"u}dge}},\ }\bibfield  {title} {\enquote {\bibinfo {title} {Clustered and deep echo state networks for signal noise reduction},}\ }\href {\doibase 10.1007/s10994-022-06135-6} {\bibfield  {journal} {\bibinfo  {journal} {Machine Learning}\ }\textbf {\bibinfo {volume} {111}},\ \bibinfo {pages} {3545--3574} (\bibinfo {year} {2022})}\BibitemShut {NoStop}%
\bibitem [{\citenamefont {Passey}, \citenamefont {Wilkes},\ and\ \citenamefont {Jamieson}(2020)}]{Passey_ChaosReservoir}%
  \BibitemOpen
  \bibfield  {author} {\bibinfo {author} {\bibfnamefont {D.~J.}\ \bibnamefont {Passey}}, \bibinfo {author} {\bibfnamefont {J.}~\bibnamefont {Wilkes}}, \ and\ \bibinfo {author} {\bibfnamefont {J.}~\bibnamefont {Jamieson}},\ }\href@noop {} {\enquote {\bibinfo {title} {Chaosreservoir},}\ }\bibinfo {howpublished} {\url{https://github.com/djpasseyjr/ChaosReservoir}} (\bibinfo {year} {2020}),\ \bibinfo {note} {accessed: 2026-05-06}\BibitemShut {NoStop}%
\bibitem [{\citenamefont {Passey}\ and\ \citenamefont {Leishman}(2020)}]{Passey_Rescomp}%
  \BibitemOpen
  \bibfield  {author} {\bibinfo {author} {\bibfnamefont {D.~J.}\ \bibnamefont {Passey}}\ and\ \bibinfo {author} {\bibfnamefont {Q.}~\bibnamefont {Leishman}},\ }\href@noop {} {\enquote {\bibinfo {title} {Rescomp},}\ }\bibinfo {howpublished} {\url{https://github.com/djpasseyjr/Rescomp}} (\bibinfo {year} {2020}),\ \bibinfo {note} {accessed: 2026-05-06}\BibitemShut {NoStop}%
\bibitem [{\citenamefont {Seyfried}(2026)}]{seyfdall_thinned_rescomp}%
  \BibitemOpen
  \bibfield  {author} {\bibinfo {author} {\bibfnamefont {D.}~\bibnamefont {Seyfried}},\ }\href@noop {} {\enquote {\bibinfo {title} {Thinned\_{R}escomp},}\ }\bibinfo {howpublished} {\url{https://github.com/seyfdall/Thinned_Rescomp}} (\bibinfo {year} {2026}),\ \bibinfo {note} {accessed: 2026-07-21}\BibitemShut {NoStop}%
\bibitem [{\citenamefont {Lymburn}\ \emph {et~al.}(2019{\natexlab{b}})\citenamefont {Lymburn}, \citenamefont {Walker}, \citenamefont {Small},\ and\ \citenamefont {J{\"u}ngling}}]{lymburn2019reservoir}%
  \BibitemOpen
  \bibfield  {author} {\bibinfo {author} {\bibfnamefont {T.}~\bibnamefont {Lymburn}}, \bibinfo {author} {\bibfnamefont {D.~M.}\ \bibnamefont {Walker}}, \bibinfo {author} {\bibfnamefont {M.}~\bibnamefont {Small}}, \ and\ \bibinfo {author} {\bibfnamefont {T.}~\bibnamefont {J{\"u}ngling}},\ }\bibfield  {title} {\enquote {\bibinfo {title} {The reservoir's perspective on generalized synchronization},}\ }\href {\doibase 10.1063/1.5120733} {\bibfield  {journal} {\bibinfo  {journal} {Chaos: An Interdisciplinary Journal of Nonlinear Science}\ }\textbf {\bibinfo {volume} {29}},\ \bibinfo {pages} {093133} (\bibinfo {year} {2019}{\natexlab{b}})}\BibitemShut {NoStop}%
\bibitem [{\citenamefont {Whiteaker}\ and\ \citenamefont {Gerstoft}(2022)}]{whiteaker2022reducing}%
  \BibitemOpen
  \bibfield  {author} {\bibinfo {author} {\bibfnamefont {B.}~\bibnamefont {Whiteaker}}\ and\ \bibinfo {author} {\bibfnamefont {P.}~\bibnamefont {Gerstoft}},\ }\bibfield  {title} {\enquote {\bibinfo {title} {Reducing echo state network size with controllability matrices},}\ }\href {\doibase 10.1063/5.0071926} {\bibfield  {journal} {\bibinfo  {journal} {Chaos: An Interdisciplinary Journal of Nonlinear Science}\ }\textbf {\bibinfo {volume} {32}},\ \bibinfo {pages} {073116} (\bibinfo {year} {2022})}\BibitemShut {NoStop}%
\bibitem [{\citenamefont {Jiang}\ and\ \citenamefont {Lai}(2019)}]{jiang2019modelfree}%
  \BibitemOpen
  \bibfield  {author} {\bibinfo {author} {\bibfnamefont {J.}~\bibnamefont {Jiang}}\ and\ \bibinfo {author} {\bibfnamefont {Y.-C.}\ \bibnamefont {Lai}},\ }\bibfield  {title} {\enquote {\bibinfo {title} {Model-free prediction of spatiotemporal dynamical systems with recurrent neural networks: Role of network spectral radius},}\ }\href {\doibase 10.1103/PhysRevResearch.1.033056} {\bibfield  {journal} {\bibinfo  {journal} {Physical Review Research}\ }\textbf {\bibinfo {volume} {1}},\ \bibinfo {pages} {033056} (\bibinfo {year} {2019})}\BibitemShut {NoStop}%
\bibitem [{\citenamefont {Rössler}(1976)}]{Rossler1976}%
  \BibitemOpen
  \bibfield  {author} {\bibinfo {author} {\bibfnamefont {O.}~\bibnamefont {Rössler}},\ }\bibfield  {title} {\enquote {\bibinfo {title} {An equation for continuous chaos},}\ }\href {\doibase https://doi.org/10.1016/0375-9601(76)90101-8} {\bibfield  {journal} {\bibinfo  {journal} {Physics Letters A}\ }\textbf {\bibinfo {volume} {57}},\ \bibinfo {pages} {397--398} (\bibinfo {year} {1976})}\BibitemShut {NoStop}%
\bibitem [{\citenamefont {THOMAS}(1999)}]{Thomas1999}%
  \BibitemOpen
  \bibfield  {author} {\bibinfo {author} {\bibfnamefont {R.}~\bibnamefont {THOMAS}},\ }\bibfield  {title} {\enquote {\bibinfo {title} {Deterministic chaos seen in terms of feedback circuits: Analysis, synthesis, "labyrinth chaos"},}\ }\href {\doibase 10.1142/S0218127499001383} {\bibfield  {journal} {\bibinfo  {journal} {International Journal of Bifurcation and Chaos}\ }\textbf {\bibinfo {volume} {09}},\ \bibinfo {pages} {1889--1905} (\bibinfo {year} {1999})},\ \Eprint {http://arxiv.org/abs/https://doi.org/10.1142/S0218127499001383} {https://doi.org/10.1142/S0218127499001383} \BibitemShut {NoStop}%
\end{thebibliography}%

\end{document}